\documentclass[lettersize,journal]{article}
\pdfoutput=1
\usepackage{arxiv}

\usepackage[normalem]{ulem}
\usepackage{multirow}
\usepackage{url}
\usepackage{graphicx}
\usepackage{subcaption}
\usepackage{array}
\usepackage{ragged2e}
\usepackage{tabularray}
\usepackage{tikz}
\usetikzlibrary{shapes.geometric, arrows.meta, positioning, calc}
\usepackage{libertine} 
\usepackage{booktabs}
\usepackage{amsmath}
\usepackage{lmodern}
\usepackage{multicol}
\usepackage[normalem]{ulem}
\usetikzlibrary{patterns}

\usepackage{wrapfig}

\usepackage{pgfplots}
\usepgfplotslibrary{colormaps}
\pgfplotsset{compat=1.18}

\usepackage{siunitx}
\usepackage[linesnumbered,ruled,vlined]{algorithm2e}
\usepackage{tcolorbox} 
\usepackage{xcolor}    

\usepackage[numbers]{natbib}

\usepackage{bbding}

\usepackage{comment}
\usetikzlibrary{matrix,positioning,arrows,backgrounds}
\usetikzlibrary{arrows.meta}
\usetikzlibrary{decorations.pathreplacing,calc}
\usetikzlibrary{fit}
\usetikzlibrary{decorations.markings}
\usetikzlibrary{chains,scopes,positioning,backgrounds,shapes,fit,shadows,calc}
\usepackage{pgfplots}
\usepackage{pgfplotstable}
\pgfplotsset{compat=1.17}

\usepgfplotslibrary{fillbetween}
\usepackage{siunitx}
\usetikzlibrary{patterns}
\usetikzlibrary{shapes.geometric}
\usepackage{multirow}
\usepackage[table,xcdraw]{xcolor}
\usetikzlibrary{calc,shapes.callouts,shapes.arrows}

\usetikzlibrary{arrows,shadows,positioning}
\usetikzlibrary{arrows.meta}

\usepgfplotslibrary{statistics}

\usepackage{siunitx}
\newcommand\BranchA{Deep}
\newcommand\BranchB{Index}

\colorlet{inputcolor}{green!15}
\colorlet{modelcolor}{blue!15}
\colorlet{branchcolor}{teal!15}
\colorlet{fusioncolor}{orange!20}
\colorlet{losscolor}{red!20}
\colorlet{outputcolor}{red!15}
\colorlet{paramcolor}{yellow!20}

\usepackage{amssymb}
\usepackage{pifont}

\def\BibTeX{{\rm B\kern-.05em{\sc i\kern-.025em b}\kern-.08em
    T\kern-.1667em\lower.7ex\hbox{E}\kern-.125emX}}
\usepackage{balance}

\pgfplotsset{compat=newest}

\pgfdeclareplotmark{mydiamond}{
    \node[diamond,minimum size=6pt,
          inner sep=0pt,draw=black,solid,fill=red] {};
}

\pgfdeclareplotmark{mytriangle}{
    \node[circle,minimum size=5pt,
          inner sep=0pt,draw=black,solid,fill=gray] {};
}

\pgfdeclareplotmark{mysquare}{
    \node[minimum size=4pt,
          inner sep=0pt,draw=black,solid,fill=blue] {};
}

\usetikzlibrary{shapes.symbols}

\usepackage{relsize}

\tikzset{
        line/.style={
            draw, ->, rounded corners = 3mm,
        }
}

\tikzset{
    *|/.style={
        to path={
            (perpendicular cs: horizontal line through={(\tikztostart)},
                                 vertical line through={(\tikztotarget)})
            -- (\tikztotarget) \tikztonodes
        }
    }
}

\usetikzlibrary{matrix}
\tikzset{ 
    table/.style={
        matrix of nodes,
        row sep=-\pgflinewidth,
        column sep=-\pgflinewidth,
        font=\scriptsize,
        nodes={
            align=center
        },
        minimum height=1.5em,
        text depth=0.5ex,
        text height=2ex,
        nodes in empty cells,
        column 1/.style={
            nodes={text width=5em}
        },
    }
}

\pgfplotsset{
    select if eq/.style 2 args={
        x filter/.code={
            \edef\tempa{\thisrow{#1}} 
            \edef\tempb{#2}           
            \ifx\tempa\tempb          
            \else
                \def\pgfmathresult{NaN} 
            \fi
        }
    }
}

\newcommand{\rev}[1]{\textcolor{black}{#1}}
\newcommand{\revB}[1]{\textcolor{black}{#1}}

\newcommand{\spectralEQ}{\mathcal{S}_I}
\newcommand{\spectralSATI}{\mathcal{S}_T}
\newcommand{\SWIROne}{\texttt{SWIR1}}
\newcommand{\SWIRTwo}{\texttt{SWIR2}}
\newcommand{\NIR}{\texttt{NIR}}

\newcommand{\STGI}{\texttt{TGI}}
\newcommand{\ACST}{\texttt{CTI}}
\newcommand{\SAI}{\texttt{SAI}}
\newcommand{\SATI}{\texttt{STI}}

\newcommand{\Band}{\textit{b}}
\newcommand{\Accum}{\texttt{acc}}

\newcommand{\BandSWIROne}{\Band_{\SWIROne}}
\newcommand{\BandSWIRTwo}{\Band_{\SWIRTwo}}
\newcommand{\BandNIR}{\Band_{\NIR}}

\newcommand{\MapDeep}{\mathbf{C}_s}
\newcommand{\MapThreshold}{\mathbf{C}_t}

\newcommand{\Map}{\mathbf{C}}
\newcommand{\Mask}{\mathbf{M}}

\newcommand{\Alpha}{\alpha}
\newcommand{\Beta}{\beta}
\newcommand{\Threshold}{\theta}
\newcommand{\Weights}{\mathbf{w}}
\newcommand{\FinalSlop}{\gamma}
\newcommand{\FinalBias}{\delta}
\newcommand{\AdjustmentMaskSlope}{\nu}
\newcommand{\sigmoid}{\sigma}

\newcommand{\SensorDomain}{d}
\newcommand{\IndexDomain}{\mathcal{K}}

\begin{document}

\title{Exploring Contextual and Interpretable Spectral Learning for Active Fire Segmentation using Multi-Sensor Landsat-8 and Sentinel-2 Data}

\author{André M. Fusioka \\
Instituto Federal de Educação, Ciência\\ e Tecnologia do Paraná (IFPR)\\
\texttt{andre.fusioka@ifpr.edu.br}\\
\And
Gabriel H. de Almeida Pereira \\
Sistema de Tecnologia e Monitoramento \\Ambiental do Paran\'{a} (SIMEPAR) \\
\texttt{gabrielpereira.2019@alunos.utfpr.edu.br}
\And
Bogdan~T.~Nassu \\
Universidade Tecnol\'{o}gica Federal do Paran\'{a} (UTFPR)\\
\texttt{btnassu@utfpr.edu.br}
\And
David~Menotti \\
 Universidade Federal do Paran\'{a} (UFPR) \\
 \texttt{menotti@inf.ufpr.br}
\And
Rodrigo~Minetto\\
Universidade Tecnol\'{o}gica Federal do Paran\'{a} (UTFPR)\\
\texttt{rminetto@utfpr.edu.br}}

\renewcommand{\shorttitle}{THE FINAL VERSION OF THIS WORK IS AVAILABLE ON IEEE Transactions on Geoscience and Remote Sensing, https://doi.org/10.1109/TGRS.2026.3754182}

\markboth{IEEE Transactions on Geoscience and Remote Sensing, Vol.~?, No.~?, ??~2026}%
{Fusioka~\MakeLowercase{\textit{et al.}}: Exploring Contextual and Interpretable Spectral Learning for Active Fire Segmentation using Multi-Sensor Landsat-8 and Sentinel-2 Data}

\shorttitle%
\footnote{A. M. Fusioka, G. H. d. A. Pereira, B. T. Nassu, D. Menotti and R. Minetto, "Exploring Contextual and Interpretable Spectral Learning for Active Fire Segmentation using Multi-Sensor Landsat-8 and Sentinel-2 Data," in IEEE Transactions on Geoscience and Remote Sensing, doi: 10.1109/TGRS.2026.3754182.}
\maketitle

\begin{abstract}
Active fire detection from satellite imagery is critical for environmental monitoring, disaster response, and climate studies. However, existing methods suffer from the lack of interpretability in deep learning models and the rigidity of threshold-based methods, especially under multi-sensor scenarios. To address these limitations, in this work we propose a hybrid dual-branch architecture that integrates hierarchical semantic feature extraction from deep architectures, with an explicit learnable spectral decision module. The proposal is explicitly designed for joint Landsat-8 and Sentinel-2 data, exploring spectral wavelength similarities for active fire.
\rev{A key novelty of our architecture is a lightweight modular differentiable threshold-based branch, which requires only 13 learnable parameters per sensor, and that can operate either independently or jointly with different deep backbones to explicitly learn spectral index-based decision rules.} Experiments on representative wildfire segmentation datasets show that the proposed method outperforms a traditional thresholding method, standalone deep models, and a recent foundation model, reaching 89.0\% precision, 85.1\% recall, and 86.8\% F1-score. 
\rev{An extensive ablation study analyzes the learned spectral parameters and its resulting decision boundaries, offering quantitative and qualitative evidence of the model's interpretability and adaptability across satellite sensors.} Code, datasets, and trained models are publicly available on GitHub\footnote{\rev{https://github.com/Minoro/hybrid-fire-segmentation}}.
\end{abstract}

\begin{keywords}
Active fire detection, multi-sensor remote sensing, hybrid deep learning models, interpretable machine learning, spectral index-based segmentation.
\end{keywords}

\section{Introduction}\label{sec:introduction}

Wildfires are critical environmental events that, although intrinsic to natural ecological cycles, have been increasingly intensified by human activity and climate change, leading to soil degradation and biodiversity loss. Small ignition events can rapidly escalate into large-scale fires, causing significant damage and risks to human life. Continuous monitoring of high-risk areas is therefore essential, and remote sensing offers a scalable way for observing large or inaccessible regions.

Active fire detection in satellite imagery has historically relied on algorithms based on spectral indices and fixed physical thresholds. Early work applied radiometric thresholds to thermal and reflective bands from sensors such as AVHRR~\cite{Giglio1999}, establishing the foundations of fire detection in multispectral imagery. These approaches were later extended to other sensors, including the Visible and Infrared Scanner (VIRS)~\cite{Giglio2000} onboard the Tropical Rainfall Measuring Mission (TRMM). In recent years, the Moderate Resolution Imaging Spectroradiometer (MODIS) sensor has played a central role in global fire monitoring, with algorithms capable of detecting fires as small as 100–300~m$^2$~\cite{Maier2013}. Its methodology has influenced detection models for other sensors, such as the Visible Infrared Imaging Radiometer Suite (VIIRS) onboard the Suomi National Polar-orbiting Partnership (Suomi NPP) satellite~\cite{Schroeder2014}.
While these sensors offer high temporal resolution, their moderate spatial resolution limits the detection of small or fragmented fires. In contrast, higher-resolution platforms such as Landsat-8 and Sentinel-2 (10–30~m) enable finer-scale detection. However, algorithms designed for these sensors~\cite{Murphy2016,Schroeder2016,Kumar2018,KatoNakamura2017,Liu2021,Hu2021} rely on rigid rules and predefined thresholds, and several challenges remain. For instance, \citet{Liangrocapart2020} proposed criteria for fire intensity classification, but without explicit thresholds, requiring manual calibration. Similarly, \citet{Cicala2018} introduced a cross-sensor spectral index without defining cutoff values for automatic segmentation. Biome-specific parameterization was explored by \citet{Hu2021}, though limited to certain ecosystems, restricting generalization. In more specialized contexts, \citet{KatoNakamura2017} proposed thresholds for volcanic thermal anomalies. \rev{Among threshold-based approaches, \citet{Murphy2016} stands out for using only three spectral bands while outperforming other Landsat-based methods, as reported in~\cite{Pereira2021,Gao2025}. In contrast to the aforementioned methods, which are sensor-specific and do not provide formulations directly applicable to both Landsat-8 and Sentinel-2,  Murphy et al. explore spectral bands with direct correspondence between both sensors, allowing the same thresholds to be employed without band resampling. This cross-sensor compatibility makes Murphy et al. especially well suited as a benchmark in our multi-sensor experimental framework.}

Deep learning (DL) approaches, including convolutional neural networks and vision transformers~\cite{YahuiLiu2021}, have emerged as effective alternatives for active fire segmentation~\cite{Pereira2021,Gao2025,Fusioka2024a,Rostami2022,Fusioka2024b}. However, models trained for a specific sensor often exhibit limited generalization to other instruments without retraining~\cite{satmae2022}.
To address this, \citet{Fusioka2024b} explored transfer learning to adapt models trained for Landsat-8 to Sentinel-2 with limited data, outperforming threshold-based methods and highlighting the potential of multi-sensor approaches.
In complementary work, \citet{Fusioka2024a} evaluated multiple architectures and showed that, despite its simplicity, U-Net remains highly competitive, outperforming more complex models such as DeepLabV3+~\cite{Chen2017} and SegFormer~\cite{Xie2021}.
More recently, the DAFDM model~\cite{Gao2025} enhanced the encoder–decoder framework with feature processing and attention mechanisms to better capture fire-related patterns in Landsat-8 imagery. Overall, DL methods overcome the limitations of manual thresholding by learning complex feature representations from data. However, they still face challenges, including the limited interpretability.

Foundation models (FMs) have recently emerged as a transformative paradigm in Earth Observation~\cite{Sun2023,satmae2022,Li2026,XuyangLi2026,JiayuanLi2026,Kirillov2023}. Unlike conventional deep learning approaches that rely on task-specific supervision, FMs leverage self-supervised learning on large-scale, multi-source satellite imagery to learn transferable representations. Transformer-based architectures enable these models to capture both local and global dependencies through self-attention, which is particularly advantageous for the complex and heterogeneous nature of high-resolution remote sensing data. Self-supervised strategies, such as contrastive learning and masked autoencoding (MAE), have been shown to substantially improve robustness and generalization~\cite{10916803}, and form the basis of most recent FM developments for multispectral and multitemporal data. A representative example is \rev{SpectralGPT}~\cite{Hong2024}, which extends the MAE framework by introducing three-dimensional spatial–spectral masking and a generative transformer operating on joint spatial–spectral tokens. Notably, it is pretrained on large-scale Sentinel-2 imagery with spectral bands consistent with those considered in this study. In general, FMs~\cite{Sun2023,satmae2022,Li2026,XuyangLi2026,JiayuanLi2026,Kirillov2023} are typically fine-tuned for downstream tasks such as scene classification, object detection, semantic segmentation, change detection, land-cover mapping, multi-label classification, and building segmentation. However, their application to active fire detection remains largely unexplored.

Although significant progress has been made, key challenges remain, including the reliance on fixed thresholds with limited adaptability, the lack of interpretability in deep learning models, and the difficulty of generalizing across sensors. To address these challenges, this work proposes a hybrid methodology that combines the representational capacity of DL models with the interpretability of threshold-based approaches. To this end, we introduce a dual-branch architecture for active fire segmentation that integrates hierarchical semantic feature extraction with an explicit, learnable spectral decision module. Specifically, the main contributions of this work are summarized as follows: (i) unlike most methods, the proposed architecture is explicitly designed for multi-sensor operation, jointly exploiting spectral correspondences across wavelengths between Landsat-8 and Sentinel-2 for active fire~\cite{Fusioka2024a} (benefiting from their complementary spatial resolutions and revisit time to improve temporal coverage in wildfire events~\cite{Murphy2016}); (ii) \rev{we propose a novel threshold-based branch that requires only 13 learnable parameters per satellite sensor, built upon four spectral index descriptors designed to capture complementary radiometric and thermal signatures of active fires, which can operate either jointly with different deep learning backbones or independently, while explicitly encoding spectral index-based decision rules through a differentiable formulation;} and (iii) we explore the foundation model \rev{SpectralGPT}~\cite{Hong2024} for multi-sensor active fire segmentation, both as a standalone approach and within the proposed framework, and provide a comparative analysis against established baselines, including U-Net~\cite{Ronneberger2015} and DAFDM~\cite{Gao2025}.

This paper is organized as follows. Section~\ref{sec:methodology} presents the proposed dual-branch architecture for active fire segmentation. Section~\ref{sec:setup} describes the experimental setup, including datasets, evaluation metrics, and implementation details. Section~\ref{sec:results} discusses the quantitative and qualitative results, comparing the proposed approach with a threshold-based method, deep learning models, and a foundation model, also providing an analysis of the proposed module and the learned parameters. \revB{Finally, Section~\ref{sec:limitations} discusses the limitations of the study}, while Section~\ref{sec:conclusion} concludes the paper and outlines directions for future work.

\section{Methodology}
\label{sec:methodology}

\begin{figure*}[t]
\centering
\resizebox{\textwidth}{!}{
\begin{tikzpicture}[
    font=\sffamily\footnotesize,
    >=Latex,
    imgframe/.style={
        rectangle, draw=gray!40, line width=1pt, fill=white,
        inner sep=3pt, drop shadow={opacity=0.3},
        align=center, rounded corners=2pt
    },
    process/.style={
        rectangle, draw=black!70, fill=black!5,
        text width=2.0cm, align=center, minimum height=0.8cm,
        rounded corners, font=\bfseries\scriptsize
    },
    domain_input/.style={
        rectangle, draw=orange!80!black, fill=orange!10,
        text width=2.5cm, align=center, minimum height=0.8cm,
        rounded corners, dashed, font=\bfseries\scriptsize
    },
    param/.style={
        ellipse, draw=orange!80!black, fill=white, dashed,
        inner sep=2pt, align=center, font=\tiny\itshape
    },
    flow/.style={->, thick, black!70, rounded corners},
    param_flow/.style={->, thick, orange!80, dashed}, 
    labeltext/.style={below=2pt, font=\scriptsize\color{black!70}}
]

    
    \node[] (input) at (1.0, 3.0) {
        \includegraphics[width=5.0cm, height=5.0cm]{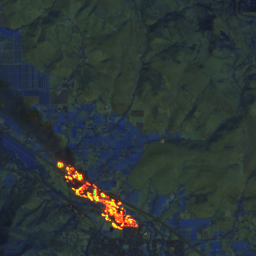}   
    };

    \node[] (segF) at (24.0, 3.0) {
        \includegraphics[width=5.0cm, height=5.0cm]{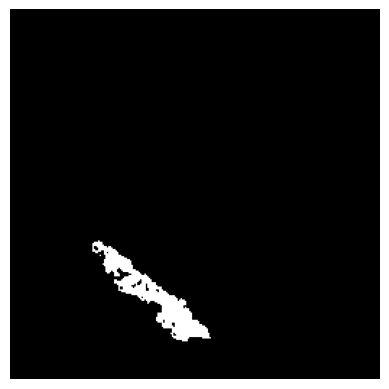}   
    };

    \node[inner sep=-2pt] (segD) at (12.0,2.9) {
        \includegraphics[width=3.0cm, height=3.0cm]{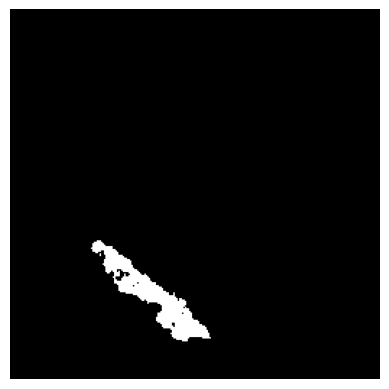}   
    };

    \node[inner sep=-2pt] (segS) at (17.9, 3.1) {
        \includegraphics[width=3.0cm, height=3.0cm]{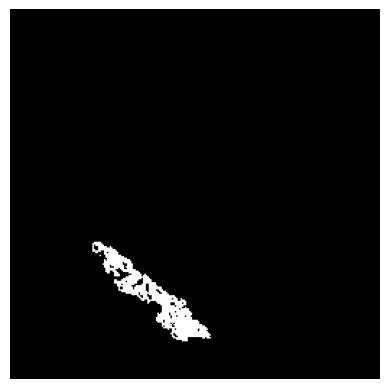}   
    };

    \node[
    align=center,
    text width=4.4cm
] at (0.8,6.2) {
    \normalsize 
    INPUT
    
    $d \in$ \{Landsat-8/Sentinel-2\} \vspace{2pt}

    Bands: $\SWIRTwo$, $\SWIROne$, $\NIR$
};

\node[
    align=center,
    text width=4cm
] at (23.8,5.8) {
    \normalsize 
    OUTPUT
};

\node[
    align=center,
    text width=4cm
] at (20.1,3.0) {
    \Large 
    $\eta$
};

    \node[] at (20.6,3.0) (fusion_op) {\large $\bigoplus$};

\begin{scope}[shift={(12.0,6.0)}]
        \node[signal, draw, signal from=east, signal pointer angle=150, text width=3.5cm, color=white, minimum height=2cm, fill=blue!60!green!60, align=center, inner sep=0pt, drop shadow] (deep) {
          \textbf{\normalsize Deep\\[0.2em] Segmentation}
\vspace{-3pt}
\begin{equation*} %
            \begin{cases} %
              \text{\normalsize U-Net} \\
              \text{\normalsize DAFDM} \\
              \text{\normalsize Spectral-GPT}
            \end{cases}
\end{equation*}

}; 
\end{scope}

\draw[dotted,very thick] (deep.south) -- (segD.north);
\draw[fill=white] (deep.south) circle (3pt);
\draw[fill=white] (segD.north) circle (3pt);

\begin{scope}[shift={(6.1,+0.0)}]
        \node[signal, draw, signal from=east, signal pointer angle=150, text width=3.5cm, color=white, minimum height=2cm, fill=blue!90!green!60, align=center, inner sep=0pt, drop shadow] (p1) {
          \textbf{\normalsize Multi-Spectral\\[0.2em] Indices Computation}

\vspace{3pt}

{\Large $\uparrow$}

\vspace{4pt}

\tikz \node[
    rectangle,
    fill=white,
    text=black,
    rounded corners=2pt,
    inner xsep=3pt,
    inner ysep=1pt,
    minimum height=0pt,
    font=\normalsize
] {Parameters: $\Alpha_d, \Beta_d$};

}; 
\end{scope}

\draw[flow] (input.east) -- ++(0.2,0) |- (deep.west);
\draw[flow] (input.east) -- ++(0.2,0) |- (p1.west);

\begin{scope}[shift={(0.0,0)}]
        \node[signal, draw, signal from=west, signal pointer angle=150, text width=3.5cm, color=white, minimum height=2cm, fill=blue!70!green!90, right=0.15cm of p1, align=center, inner sep=0pt, drop shadow] (p2) {
          \textbf{\normalsize Spectral\\[0.2em] Thresholding}

\vspace{3pt}

{\Large $\uparrow$}

\vspace{4pt}

\tikz \node[
    rectangle,
    fill=white,
    text=black,
    rounded corners=2pt,
    inner xsep=3pt,
    inner ysep=1pt,
    minimum height=0pt,
    font=\normalsize
] {Parameters: $\Threshold_{d,k}$, $\AdjustmentMaskSlope_{d}$};

}; 
\end{scope}

\begin{scope}[shift={(0.0,0)}]
        \node[signal, draw, signal from=west, signal pointer angle=150, text width=3.5cm, color=white, minimum height=2cm, fill=blue!70!green!90, right=0.15cm of p2, align=center, inner sep=0pt, drop shadow] (p3) {
          \textbf{\normalsize Weighted Spectral\\[0.2em] Sum ($\sum$)}

\vspace{3pt}

{\Large $\uparrow$}

\vspace{4pt}

\tikz \node[
    rectangle,
    fill=white,
    text=black,
    rounded corners=2pt,
    inner xsep=3pt,
    inner ysep=1pt,
    minimum height=0pt,
    font=\normalsize
] {Parameters: $\Weights_{d,k}$};

}; 
\end{scope}

\begin{scope}[shift={(0.0,0)}]
        \node[signal, draw, signal from=west, signal pointer angle=150, text width=3.5cm, color=white, minimum height=2cm, fill=blue!70!green!90, right=0.15cm of p3, align=center, inner sep=0pt, drop shadow] (p4) {
          \textbf{\normalsize Spectral\\[0.2em] Segmentation}

\vspace{3pt}

{\Large $\uparrow$}

\vspace{4pt}

\tikz \node[
    rectangle,
    fill=white,
    text=black,
    rounded corners=2pt,
    inner xsep=3pt,
    inner ysep=1pt,
    minimum height=0pt,
    font=\normalsize
] {Parameters: $\FinalSlop_{d}, \FinalBias_{d}$};

}; 
\end{scope}

\draw[flow] (p4.east) -- ++(0.4,0) -| (fusion_op.south);
\draw[flow] (deep.east) -- ++(0.4,0) -| (fusion_op.north);
\draw[flow] (fusion_op) -- (segF);

\coordinate (base) at (3.5,-4.9);

\fill[blue!90!green!60] (0.7,-1.7) rectangle (21.8,-7.2);

\draw[dotted,very thick] (6.1,-1.1) -- (6.1,-1.8);
\draw[fill=white] (6.1,-1.1) circle (4pt);
\draw[fill=white] (6.1,-1.8) circle (4pt);

\node[] (stgi) at (base) {
    \begin{tabular}{c}
        \includegraphics[width=5.0cm,height=5.0cm]{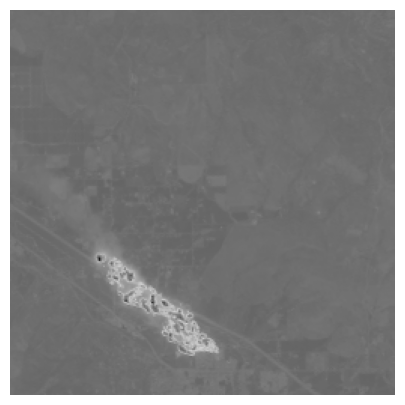} \\ 
        \\
        \Large {\STGI}
    \end{tabular}
};

\node[] (acst) at ($(base)+(5.2,0)$) {
    \begin{tabular}{c}
        \includegraphics[width=5.0cm,height=5.0cm]{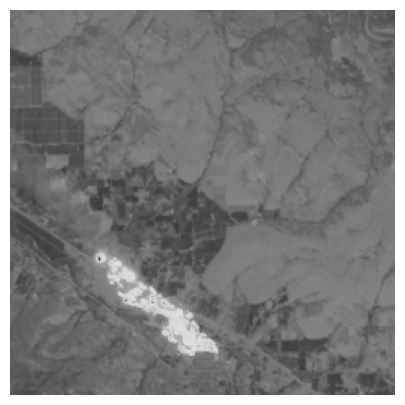} \\
        \\
        \Large {\ACST}
    \end{tabular}
};

\node[] (sai) at ($(base)+(10.4,0)$) {
    \begin{tabular}{c}
        \includegraphics[width=5.0cm,height=5.0cm]{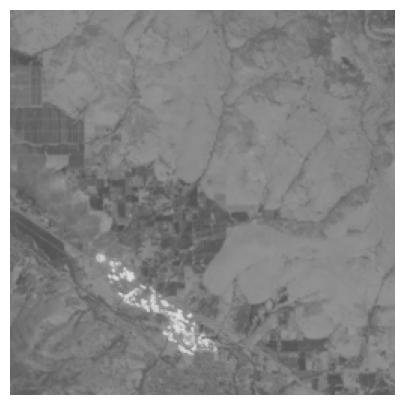} \\
        \\
        \Large {\SAI}
    \end{tabular}
};

\node[] (sati) at ($(base)+(15.6,0)$) {
    \begin{tabular}{c}
        \includegraphics[width=5.0cm,height=5.0cm]{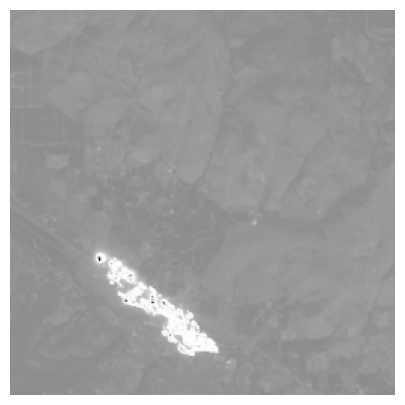} \\
        \\
        \Large {\SATI}
    \end{tabular}
};

\draw[dotted,very thick] (p4.north) -- (segS.south);
\draw[fill=white] (p4.north) circle (3pt);
\draw[fill=white] (segS.south) circle (3pt);

\node[] (L1) at (5.3,4.3) {\normalsize {\BranchA} branch (D)};
\node[] (L1) at (5.3,2.0) {\normalsize {\BranchB} branch (I)};

\node[] at (20.11,4.8) (fusion_op) {\Large $\Map_s^{(i)}$};

\node[] at (20.11,1.5) (fusion_op) {\Large $\MapThreshold^{(i)}$};

\end{tikzpicture}
}
\caption{Schematic overview of the proposed dual-branch framework: the model receives multi-spectral inputs (SWIR-2, SWIR-1, and NIR) together with a domain identifier indicating the sensor (Landsat-8 or Sentinel-2). The upper branch performs semantic segmentation using a deep backbone, while the lower branch computes spectral indices ({\STGI}, {\ACST}, {\SAI}, and {\SATI}) and applies sensor-specific learnable thresholding functions with corresponding adjustment parameters. The outputs of both branches are fused to produce the final active fire segmentation map.}
\label{fig:visual_pipeline}
\end{figure*}
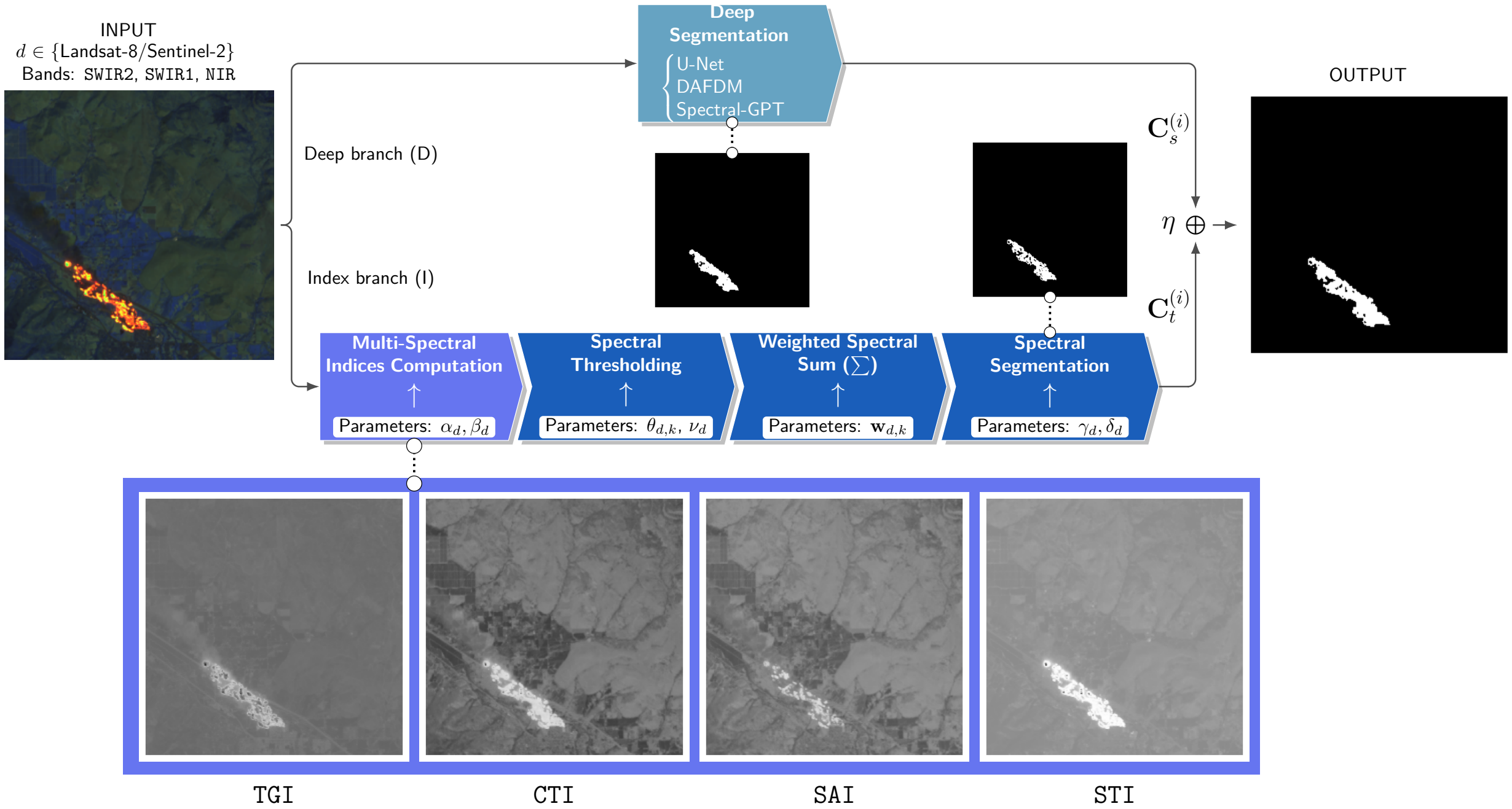

This section presents the proposed dual-branch architecture for active fire segmentation, summarized in Fig.~\ref{fig:visual_pipeline}. 
The model has two parallel streams trained jointly under a unified objective. The upper branch consists of a deep semantic backbone --- we tested three options: U-Net (31M parameters), DAFDM (24.7M), or \rev{SpectralGPT} (110.9M), representing convolutional and transformer-based paradigms for dense contextual modeling. The lower branch comprises the proposed Index Branch, a compact spectral module with only 26 trainable parameters that learns differentiable cut-off functions directly from sensor-specific inputs. The end-to-end formulation enables optimization of threshold parameters without manual calibration. After convergence, the Index Branch can be decoupled and deployed independently as a lightweight active fire detector.

Training is performed using Level-1C Top-of-Atmosphere imagery acquired by Landsat-8 (OLI) and Sentinel-2 (MSI). A central premise of this work is the exploitation of spectral correspondences between these sensors, enabling operation with either satellite independently or with both jointly. As summarized in Table~\ref{table:bands}, both instruments provide bands in the Near-Infrared (NIR), Short-Wave Infrared 1 (SWIR-1), and Short-Wave Infrared 2 (SWIR-2) regions, which are commonly employed for thermal anomaly detection~\cite{Murphy2016}. 
\rev{The selection of these bands is further supported by previous empirical studies~\cite{Pereira2021,Fusioka2024a}, which have systematically evaluated individual and combined spectral responses and have shown that this three-band configuration allows effective active fire detection while reducing bandwidth and storage requirements.}
\begin{table}[!htb] 
\centering
\caption{Spectral comparison of NIR and SWIR bands from Landsat-8 (L8) and Sentinel-2 (S2).}
\label{table:bands}
\setlength{\tabcolsep}{8pt} 
\renewcommand{\arraystretch}{1.25}

\begin{tabular}{l c c c c}
    \toprule
    \multirow{2}{*}{\textbf{Description}} & \textbf{Landsat-8} & \textbf{Sentinel-2} & \textbf{Res.} & \textbf{Res.} \\
     & \textit{Band ($\lambda$)} & \textit{Band ($\lambda$)} & \textit{(L8)} & \textit{(S2)} \\
    \midrule
    
    \multicolumn{5}{l}{\cellcolor{gray!10}\textit{\textbf{NIR (Near Infrared)}}} \\
   
    \textbf{NIR Nar.} & \textbf{5 (0.85--0.88)} & \textbf{8A (0.86--0.88)} & \textbf{30} & \textbf{20} \\
    
    \midrule
    \multicolumn{5}{l}{\cellcolor{gray!10}\textit{\textbf{SWIR (Short-Wave Infrared)}}} \\
    
    \textbf{SWIR-1} & \textbf{6 (1.57--1.65)} & \textbf{11 (1.57--1.66)} & \textbf{30} & \textbf{20} \\
    \textbf{SWIR-2} & \textbf{7 (2.11--2.29)} & \textbf{12 (2.10--2.28)} & \textbf{30}  & \textbf{20} \\
    
    \bottomrule
\end{tabular}
\end{table}

No atmospheric correction or explicit radiometric calibration is applied. Instead of defining thresholds in physical radiometric units, the model learns discriminative decision functions directly from normalized Digital Numbers (DNs), thereby simplifying the processing pipeline and avoiding dependence on auxiliary metadata. \rev{Nevertheless, atmospheric correction may further reduce radiometric variability and improve cross-scene and cross-sensor generalization. 
A systematic evaluation of atmospheric correction methods, such as LaSRC~\cite{8517622} and Sen2Cor~\cite{Sen2Cor}, within the proposed framework, remains an open topic for future investigation.}

\rev{The normalization procedures adopted in this work preserve the native radiometric representations of each sensor while mapping the inputs to numerically stable ranges suitable for network optimization. Landsat-8 imagery, distributed as 16-bit digital numbers, is normalized by dividing pixel values by $65,535$, whereas Sentinel-2 Level-1C products, which encode scaled Top-of-Atmosphere reflectance values, are normalized by dividing pixel values by $10,000$. Consequently, the relative radiometric relationships within each sensor are preserved, although distinct intensity distributions remain due to differences in acquisition systems and radiometric conventions.
Rather than imposing explicit cross-sensor radiometric harmonization, the framework allows these distributional differences to be absorbed by the learnable parameters of the network.} Consequently, threshold estimation remains fully data-driven while preserving deployment simplicity and avoiding additional preprocessing steps.

\subsection{Semantic Segmentation Backbone}
\label{sec:semantic_backbone}

The Semantic Backbone is responsible for learning hierarchical and contextual feature representations. By modeling spatial dependencies and textural patterns, it produces a semantic segmentation map, denoted as $\Map_s$, which is subsequently fused with the output of the Index Branch in the dual-branch configuration, although it can also be evaluated independently.

To evaluate the influence of architectural design, we consider three representative paradigms spanning convolutional and transformer-based models. Architectural details are briefly summarized below, but the reader should refer to the original works for detailed descriptions.

U-Net~\cite{Ronneberger2015} follows a symmetric encoder–decoder structure with skip connections that preserve fine-grained spatial information during upsampling.  Prior studies have reported superior performance of U-Net for active fire detection in comparison to both traditional thresholding approaches and more complex deep architectures~\cite{Pereira2021,Fusioka2024a,Gao2025,Tran2025}. Given its consistent effectiveness across remote sensing segmentation benchmarks in this field, it is used as the baseline model in this study.

DAFDM~\cite{Gao2025} (\emph{Discerning Active Fire Detection Model}) is a recent convolutional network specifically designed for active fire detection in medium-resolution satellite imagery. Built upon a VGG16 backbone, it incorporates an Enhanced Feature Processing Module, which dynamically aggregates shallow and deep feature levels, employing the Efficient Channel Attention mechanism to recalibrate the saliency of individual feature maps~\cite{Wang2020}. \rev{Since DAFDM has been shown to outperform several established convolutional and attention-based segmentation architectures for active fire segmentation, including DeepLabV3+, HRNet, PSPNet, BiSeNet, DANet, and SegNeXt~\cite{Gao2025}, we selected it as our semantic convolutional baseline because it provides a recent, domain-specific, and highly competitive benchmark for this task.}

To assess the potential of foundation models, we employ \rev{SpectralGPT}~\cite{Hong2024}, a Vision Transformer–based architecture explicitly designed for multi-spectral remote sensing imagery. Unlike models adapted from standard RGB domains, \rev{SpectralGPT} operates directly on spectral inputs and leverages a 3D masking strategy to jointly model spatial context and inter-band correlations. Within our pipeline, we adopt the pre-trained \rev{SpectralGPT+} encoder (trained on fMoW-Sentinel~\cite{Fmow2022} and BigEarthNet~\cite{Bigearthnet2019}) as a feature extractor, followed by a decoder fine-tuned for binary segmentation. \rev{Hereafter, we refer to this pre-trained version simply as \rev{SpectralGPT} for brevity.}

\rev{SpectralGPT} was originally evaluated for atmospheric segmentation rather than active fire detection, but its architecture allows straightforward adaptation to this new application with minimal modifications. Specifically, the input layer was reconfigured to handle $3 \times 256 \times 256$ tensors, yielding higher-resolution feature representations ($32 \times 32$ instead of $16 \times 16$). In addition, the initial linear projection was replaced with a compact multilayer perceptron (MLP) to enable a more expressive transformation of channel features into the latent embedding space. \rev{The MLP dimensions consist of an initial linear layer expanding the token representation from 1 to 16 dimensions, followed by a second linear layer compressing it back to 1 dimension. The decoder relies on a Multi-Scale Feature Pyramid Network (FPN), the same used by the original architecture, it receives the $32 \times 32$ feature maps from the encoder and utilizes a series of transposed convolutions to iteratively up-sample the representations back to $256 \times 256$ resolution, preserving fine-grained spatial boundaries of the active fire anomalies. All layers were kept unfrozen during training, allowing both the pre-trained weights and the newly introduced MLP and FPN structures to adapt to the specific target bands.}

\subsection{Learnable Index Branch}~\label{sec:threshold_branch}

In contrast to conventional architectures that rely exclusively on convolutional and transformer layers for active fire feature extraction, we developed a dedicated module named \textit{Index Branch} (Fig.~\ref{fig:visual_pipeline}), which explicitly models the decision logic of classical spectral index–based fire detection methods, while introducing a key innovation: rigid decision boundaries are replaced by differentiable activation functions parameterized by learnable weights. While conventional methods rely on fixed thresholds, e.g: ~\citet{Murphy2016} checks $(\BandSWIRTwo/\BandSWIROne \ge 1.4)\;\texttt{AND}\; (\BandSWIRTwo/\BandNIR \ge 1.4) \;\texttt{AND}\; \BandSWIRTwo \ge 0.15$ as one criteria; ~\citet{Hu2021} uses $\BandNIR \le 0.727\times\BandSWIRTwo-0.11$, for a biome --- the proposed approach finds the decision threshold through backpropagation.

As formalized in Algorithm~\ref{alg:threshold_branch}, the module operates on a $3 \times H \times W$ satellite image ($H$=$W$=256 in this work, following the patch dimensions provided by the source datasets). The input channels represent $\BandSWIRTwo$, $\BandSWIROne$, and $\BandNIR$ spectral bands, widely used for active fire segmentation~\cite{Murphy2016,Fusioka2024a,Gao2025} --- along with a domain identifier $\SensorDomain\ \in \{L8, S2\}$ specifying the source sensor, Landsat-8 or Sentinel-2 respectively.
Operating in a pixel-wise manner, the Index Branch computes a predefined set of spectral indices derived from the bands and applies adaptive thresholds to isolate fire signatures within these spectral domains.

\begin{algorithm}[!hbt]
    \SetKwInOut{Input}{input}
    \SetKwInOut{Output}{output}
    \SetKwFor{ForEach}{for each}{}{}
    \SetKw{Choose}{choose}
    \SetKw{From}{from}
    
    \DontPrintSemicolon
    
    \caption{Index Branch}
    \label{alg:threshold_branch}
    
    \KwIn{Multispectral bands $\BandSWIRTwo$, $\BandSWIROne$ and $\BandNIR$, where $\Band \in \mathbb{R}^{H \times W}$; and domain $d \in \{L8, S2\}$}
    \KwOut{Confidence Map $\MapThreshold \in [0, 1]^{H \times W}$}
    
    \BlankLine
    \hrule 
    \BlankLine

    \tcc{\footnotesize{Index Set Definition}}
    $\mathcal{K} \leftarrow \{\STGI, \ACST, \SAI, \SATI\}$\;\label{step:indexSet}
    
    \BlankLine
    
    \tcc{\footnotesize{Trainable Domain-Specific Parameters}}
    $\{\Alpha_d, \Beta_d\} \leftarrow \textsc{\small Get-SATI-Params}\;(d)$\;\label{step:get-sati-params}
    $\{\Threshold_{d,k}, \Weights_{d,k}\}_{k \in \mathcal{K}} \leftarrow \textsc{\small Get-Thresholds-\&-Weights}\;(d)$\;\label{step:get-threshold-weights}
    $\{\AdjustmentMaskSlope_{d}, \FinalSlop_{d}, \FinalBias_{d} \} \leftarrow \textsc{\small Get-Adjustment-Parameters}\;(d)$\;\label{step:get-adjustment-parameters}
    \vspace{0.12cm} 

    \tcc{\footnotesize{Multi-Spectral Indices Calculation}}
    \vspace{0.12cm}

$\mathbf{I}_{\STGI} \leftarrow {\spectralEQ}\;({\Band}_{\SWIRTwo},{{\Band}_\SWIROne})$ \tcc{\footnotesize{See Eq.~(\ref{eq:general_index})}}\label{step:stgi}
$\mathbf{I}_{\ACST} \leftarrow {\spectralEQ}\;({\Band}_{\SWIRTwo},{{\Band}_\NIR})\;\;$
\tcc{\footnotesize{See Eq.~(\ref{eq:general_index})}}\label{step:acst}
$\mathbf{I}_{\SAI} \leftarrow {\spectralEQ}\;({\Band}_{\SWIROne},{\Band}_{\NIR})\;\;\;$
\tcc{\footnotesize{See Eq.~(\ref{eq:general_index})}}\label{step:sai}
%
%
$\mathbf{I}_{\SATI} \leftarrow \spectralSATI\;(\alpha_d, \beta_d, {\Band}_{\SWIRTwo}, {\Band}_{\SWIROne})$ \tcc{\footnotesize{See Eq.~(\ref{eq:Isati})}}\label{step:sati}

    \vspace{0.12cm}
    
    \tcc{\footnotesize{Differentiable Soft-Thresholding \& Aggregation}}
    $\mathbf{M}_{\Accum} \leftarrow 0^{H \times W}$\;

     $\{\mathbf{I}_k\}_{k \in \mathcal{K}} \leftarrow \{\mathbf{I}_{\STGI}, \mathbf{I}_{\ACST}, \mathbf{I}_{\SAI}, \mathbf{I}_{\SATI}\}$\label{step:Iindex}\;
    \For{$k \in \mathcal{K}$}{\label{step:index-iteration}
        $\Mask_k \leftarrow \sigmoid\Big( \AdjustmentMaskSlope_{d} \times (\mathbf{I}_k - \Threshold_{d,k}) \Big)$\;\label{step:soft-threshold}
        $\Mask_{\Accum} \leftarrow \Mask_{\Accum} + (\Weights_{d,k} \times \Mask_k)$\;\label{step:aggregation}
    }
    $\MapThreshold \leftarrow \sigmoid( \gamma_{d} \times (\Mask_{\Accum} - \delta_{d}))$\;\label{step:final-threshold}
    \Return $\MapThreshold$\label{alg:output_threshold_branch}
\end{algorithm}

At the beginning of Algorithm~\ref{alg:threshold_branch} (Steps~\ref{step:indexSet}–\ref{step:get-adjustment-parameters}), we define the index set and retrieve the domain-specific trainable parameters associated with each sensor $\SensorDomain$. In Step~\ref{step:get-sati-params}, the learned scalars $\Alpha_{\SensorDomain}, \Beta_{\SensorDomain} \in \mathbb{R}^{\SensorDomain}$ modulate the relationship between $\BandSWIRTwo$ and $\BandSWIROne$ when computing the {\SATI} index (Step~\ref{step:sati}). Subsequently, Step~\ref{step:get-threshold-weights} retrieves the thresholds and aggregation weights, $\Threshold_{\SensorDomain,\IndexDomain}, \Weights_{\SensorDomain,\IndexDomain} \in \mathbb{R}^{\SensorDomain \times \IndexDomain}$. These trainable parameters are used to generate and combine the latent masks produced by the Index Branch.

Step~\ref{step:get-adjustment-parameters} retrieves the trainable activation-control parameters $\AdjustmentMaskSlope_{\SensorDomain}, \FinalSlop_{\SensorDomain}, \FinalBias_{\SensorDomain} \in \mathbb{R}^{\SensorDomain}$. The shared contrast factor $\AdjustmentMaskSlope_{\SensorDomain}$ regulates the steepness of the soft thresholding (larger values approximate a step function) across all indices within a domain, promoting stable gradient propagation and uniform thresholding sharpness, while $\FinalSlop_{\SensorDomain}$ and $\FinalBias_{\SensorDomain}$ modulate the final activation that produces the confidence map $\MapThreshold$. Given $|\SensorDomain| = 2$ and $|\IndexDomain| = 4$, the proposed formulation optimizes 13 trainable parameters per sensor, resulting in 26 parameters in total when processing Landsat-8 and Sentinel-2 images simultaneously.
The trainable parameters were empirically initialized, setting the thresholds ($\theta_{\SensorDomain,\IndexDomain}$) to 0.5, while $\AdjustmentMaskSlope_{\SensorDomain}$ was initialized as 10 to approximate a step function while still being differentiable. The aggregation weights ($\Weights_{\SensorDomain,\IndexDomain}$) were initialized as 0.25, assigning equal importance to all thresholds. The SATI parameters were initialized as $\Alpha_{\SensorDomain}=3.0$, $\Beta_{\SensorDomain}=0.5$, and the terminal parameters as $\FinalSlop_{\SensorDomain}=5.0$, $\FinalBias_{\SensorDomain}=0.5$.

The precise delineation of thermal anomalies requires the exploitation of multiple inter-band spectral relationships to effectively discriminate active fire from complex background clutter, such as bare soil and specular reflections. To characterize thermal anomalies and spectral divergence across infrared bands, we defined a \emph{generalized normalized spectral contrast operator} $\spectralEQ$ to capture the relative spectral contrast between two bands while maintaining invariance to global intensity scaling, namely
\begin{equation}
\spectralEQ (\Band_i, \Band_j) = \frac{\Band_i - \Band_j}{\Band_i + \Band_j + \epsilon}
\label{eq:general_index}
\end{equation}
where $\Band_i$ and $\Band_j$ denote the reflectance (or radiance values) of each corresponding spectral band, and $\epsilon \in \mathbb{R}^+$ is a small constant to prevent division by zero. 

From $\spectralEQ$, we derive three complementary indices (Steps~\ref{step:stgi}--\ref{step:sai} in Alg.~\ref{alg:threshold_branch}), obtained through systematic combinations of the considered spectral bands and specifically formulated to capture fire-related spectral signatures:
\begin{itemize}
    \item \textbf{Thermal Growth Index ($\STGI$):} 
    defined as $\spectralEQ({\Band}_{\SWIRTwo}, {\Band}_{\SWIROne})$, it quantifies the normalized spectral contrast within the short-wave infrared domain. Physically, active fire fronts exhibit increased radiant emittance in $\SWIRTwo$ ($2.2\,\mu$m) relative to $\SWIROne$ ($1.6\,\mu$m)~\cite{Murphy2016}, producing a characteristic positive spectral slope. By explicitly modeling this intra-\texttt{SWIR} divergence, $\STGI$ enhances sensitivity to high-temperature sources while suppressing background reflectance variability.

    \item \textbf{Contrast Thermal Index ($\ACST$):} 
    given by $\spectralEQ({\Band}_{\SWIRTwo}, {\Band}_{\NIR})$, it measures the spectral decoupling between thermal emission and predominantly reflective vegetation or soil responses. Elevated values, therefore, indicate regions with strong thermal dominance over reflective components, reinforcing the detection of actively burning regions.

    \item \textbf{Spectral Anomaly Index ($\SAI$):} 
    defined as $\spectralEQ({\Band}_{\SWIROne}, {\Band}_{\NIR})$, it evaluates the spectral slope between $\SWIROne$ and $\NIR$, providing a complementary characterization of anomaly patterns. While less directly tied to peak thermal emission than $\STGI$, this contrast captures transitional or lower-intensity combustion effects and fire-affected surfaces, improving robustness in scenarios where thermal dominance is attenuated.
\end{itemize}

In contrast to the previously static spectral indices with fixed formulations, the 
\textbf{Spectral Thermal Index ($\SATI$)} 
(Step~\ref{step:sati} in Alg.~\ref{alg:threshold_branch}) 
introduces a domain-conditioned parametrization of the \texttt{SWIR} contrast. 
Specifically, $\SATI$ dynamically modulates the relationship between 
${\Band}_{i} = \Band_{\SWIRTwo}$ and 
${\Band}_{j} = \Band_{\SWIROne}$ 
through the learned coefficients $\Alpha_{d}$ and $\Beta_{d}$:
\begin{equation}
    \spectralSATI\;(\alpha_d, \beta_d, {\Band}_{i}, {\Band}_{j}) = 
    \tanh \Big( \alpha_d \times (\Band_i - \beta_d \times \Band_j) \Big)
    \label{eq:Isati}
\end{equation}
where the hyperbolic tangent activation constrains the index response to the interval 
$[-1,1]$, promoting numerical stability and mitigating gradient amplification during the training optimization. 

Conceptually, the adoption of the four spectral contrast operators shifts the analysis from absolute radiometric intensities to relative inter-band dominance. Rather than applying fixed thresholds to individual bands (e.g., $\Band_{\SWIRTwo}$), the model evaluates the relative strength of thermal emission with respect to complementary spectral channels,  such as ${\Band_\NIR}$, thereby improving robustness under varying illumination, atmospheric conditions and sensor-specific radiometric scaling. 
Fig.~\ref{fig:visual_pipeline} presents the {\STGI}, {\ACST}, {\SAI}, and {\SATI} responses for a scene containing active fire, highlighting their ability to discriminate fire pixels from surrounding non-fire areas.

After generating the spectral index maps (Step~\ref{step:Iindex}), the algorithm applies a differentiable soft-thresholding operator to each index $k \in \mathcal{K}$ (Steps~\ref{step:index-iteration}–\ref{step:soft-threshold}), where $\Threshold_{d,k}$ defines the decision boundary and $\AdjustmentMaskSlope_d$  controls the steepness of the sigmoid curve. 
This operation replaces rigid binary decisions with a smooth activation function, mapping each index response into a latent confidence mask $\Mask_k \in [0,1]^{H \times W}$. The sigmoid thus acts as a differentiable logic gate, enabling gradient-based optimization while preserving the semantic interpretation of rule-based criteria. Each resulting mask encodes the confidence of active fire presence conditioned on the spectral behavior captured by its corresponding index.
Although the operator itself is based on a conventional sigmoid formulation, its integration within the proposed framework \revB{allows spectral indices} to be associated with adaptive decision boundaries that are jointly optimized with the network parameters.

The individual masks are subsequently combined through a weighted summation (Step~\ref{step:aggregation}) to produce the accumulated response $\Mask_{\Accum}$. The learnable weights $\Weights_{d,k}$ allow the model to adaptively modulate the relative contribution of each spectral criterion according to the sensor domain. This mechanism provides flexibility to accommodate radiometric and calibration differences between sensors, enabling domain-specific emphasis on the most discriminative spectral patterns. Finally, in Step~\ref{step:final-threshold}, the aggregated response is transformed by a terminal sigmoid activation scaled and shifted by $\FinalSlop_d$ and $\FinalBias_d$, respectively, yielding the confidence map $\MapThreshold \in [0,1]^{H \times W}$.

\subsection{Feature Fusion}~\label{sec:fusion}

The dual-branch feature fusion mechanism is designed to balance high-level spatial-contextual representations learned by the semantic backbone with pixel-level spectral decision criteria derived from the learnable thresholding operator. During training, the network adaptively determines the relative contribution of each branch.

Formally, given a training set 
$\{(\mathbf{X}_i,\mathbf{Y}_i)\}_{i=1}^{N}$,
where $N$ denotes the number of training samples, $\mathbf{X}_i \in \mathbb{R}^{3 \times H \times W}$ denotes an input tensor and $\mathbf{Y}_i$ its corresponding ground-truth binary mask, together with a satellite domain indicator $d \in \{L8, S2\}$, the model \revB{computes}
\begin{equation}
c_s^{(i)} = f_s(\mathbf{X}_i; \Theta_s), \quad
c_t^{(i)} = f_t(\mathbf{X}_i, d; \Theta_t),
\end{equation}
where $\Theta_s$ and $\Theta_t$ denote the learnable parameters of the Semantic backbone and the {\BranchB} branch, respectively, and $f_s(\cdot;\Theta_s)$ and $f_t(\cdot,d;\Theta_t)$ define the corresponding parametric mappings from the input space to pixel-wise \revB{logits. These logits are converted into two pixel-wise probability maps:}
\revB{\begin{equation}
\MapDeep^{(i)} = \sigma(c_s^{(i)}), \quad
\MapThreshold^{(i)} = \sigma(c_t^{(i)}),
\end{equation}}
where $\sigma(\cdot)$ denotes the sigmoid activation.

\revB{Fusion is performed through a weighted linear combination of the two branch probability maps, as follows:}

\begin{equation}
\mathbf{\hat{Y}}_i
=
\eta \times \MapDeep^{(i)}
+
(1-\eta) \times \MapThreshold^{(i)}
\end{equation}
\revB{where $\eta = \sigma(\phi) \in [0,1]$, with $\phi$ being a trainable fusion weight, initialized so that $\eta=0.5$. The fused output $\mathbf{\hat{Y}}_i$ is a probability map.}

During training, the model parameters 
\revB{$\Theta = \{\Theta_{\text{s}}, \Theta_{\text{t}}, \phi\}$ }
are optimized by minimizing 
\begin{equation}
\min_{\Theta}
\;
\frac{1}{N}
\sum_{i=1}^{N}
\mathcal{L}\big(\mathbf{X}_i, \mathbf{Y}_i\big),
\end{equation}
where $\mathcal{L}$ is the loss function defined as

\revB{\begin{equation}
\begin{aligned}
\mathcal{L}
={}&
\mathcal{L}_{\mathrm{BCE}}\big(c_s^{(i)}, \mathbf{Y}_i\big)
+
\mathcal{L}_{\mathrm{BCE}}\big(c_t^{(i)}, \mathbf{Y}_i\big)
\\
&+
\mathcal{L}_{\mathrm{BCE}}\big(\operatorname{logit}(\mathbf{\hat{Y}}_i), \mathbf{Y}_i\big),
\end{aligned}
\end{equation}}
where $\mathcal{L}_{\mathrm{BCE}}(\cdot,\cdot)$ represents the binary cross-entropy loss \revB{computed from logits, and $\operatorname{logit}(\cdot)$ denotes the conversion of a probability map to logits.}

At inference time, the final segmentation mask is obtained by thresholding the fused probability map $\mathbf{\hat{Y}}_i$.

\section{Experimental Setup}~\label{sec:setup}

This section describes the experimental settings and evaluation metrics (Section~\ref{sec:settings}), along with the datasets and experimental protocol employed in this study (Section~\ref{sec:protocol}).

\subsection{Settings and Metrics}\label{sec:settings}

Experiments were run on an Ubuntu workstation equipped with an NVIDIA RTX 4000 GPU (20 GB VRAM). To improve generalization and reduce overfitting, random horizontal and vertical flips were applied to the training samples as data augmentation. The batch size was set to 16 for CNN-based models (U-Net and DAFDM) and reduced to 8 for the transformer-based \rev{SpectralGPT} due to its higher memory demand. Training was performed for up to 50 epochs with early stopping (patience = 10) based on validation loss. Optimization used AdamW with an initial learning rate of $1 \times 10^{-4}$ for the U-Net, due to better results in exploratory experiments, and $1 \times 10^{-3}$ for DAFDM, and a scheduler that reduced the rate by a factor of 0.5 after 5 plateau epochs. For the \rev{SpectralGPT} backbone (initialized with pre-trained weights), a lower learning rate of $1 \times 10^{-5}$ was required to avoid divergence. When integrated into the proposed hybrid pipeline, a differential learning rate strategy was adopted: the pre-trained backbone was fine-tuned at $1 \times 10^{-5}$, while the newly introduced {\BranchB} branch was trained at $1 \times 10^{-3}$. All parameters were jointly optimized without freezing.

To quantitatively evaluate segmentation performance, we adopt the standard pixel-wise Precision ($P$), Recall ($R$), and F1-score ($F$) metrics:

\begin{equation*}
P = \frac{\texttt{TP}}{\texttt{TP} + \texttt{FP}} \quad
R = \frac{\texttt{TP}}{\texttt{TP} + \texttt{FN}} \quad
F = 2 \times \frac{P \times R}{P + R}
\end{equation*}
\noindent where $\texttt{TP}$ denotes true positives (correctly identified fire pixels), $\texttt{FP}$ corresponds to false positives (commission errors), and $\texttt{FN}$ represents false negatives (omission errors). 

\rev{Since wildfire detection is inherently a highly imbalanced segmentation problem, with active fire pixels occupying only a small fraction of the image domain, these metrics are particularly suitable because they are independent of the large number of true negative background pixels.} 

All metrics are computed at the pixel level using globally accumulated statistics over the entire test set within each fold. Specifically, $\texttt{TP}$, $\texttt{FP}$, and $\texttt{FN}$ are accumulated across all test images before computing the final metrics. Therefore, the reported values reflect global per-pixel segmentation performance rather than an average of per-image or per-patch scores.

\subsection{Datasets and Experimental Protocol}~\label{sec:protocol}

Experiments were carried out on two multispectral datasets, the Landsat-8 provided by~\citet{Pereira2021} and Sentinel-2 provided by~\citet{Fusioka2024b}, both manually annotated by a remote sensing specialist.
The Landsat-8 dataset comprises 13 globally distributed scenes acquired in September 2020, including 10 fire-positive and 3 negative scenes provided in 16-bit TIFF format at 30\,m spatial resolution. Each scene has approximately $7,600 \times 7,600$, and was partitioned into non-overlapping $256 \times 256$ patches, resulting in 9,044 multispectral samples paired with expert-annotated binary masks ($\approx$ 12\,GB uncompressed). For Sentinel-2, we employed 26 global scenes (22 positive and 4 negative), with $5,490 \times 5,490$ pixels each, processed into 11,466 non-overlapping $256 \times 256$ patches ($\approx$ 8.6\,GB uncompressed). 

\begin{figure}[!htb]
    \centering
    \includegraphics[width=1.0\linewidth]{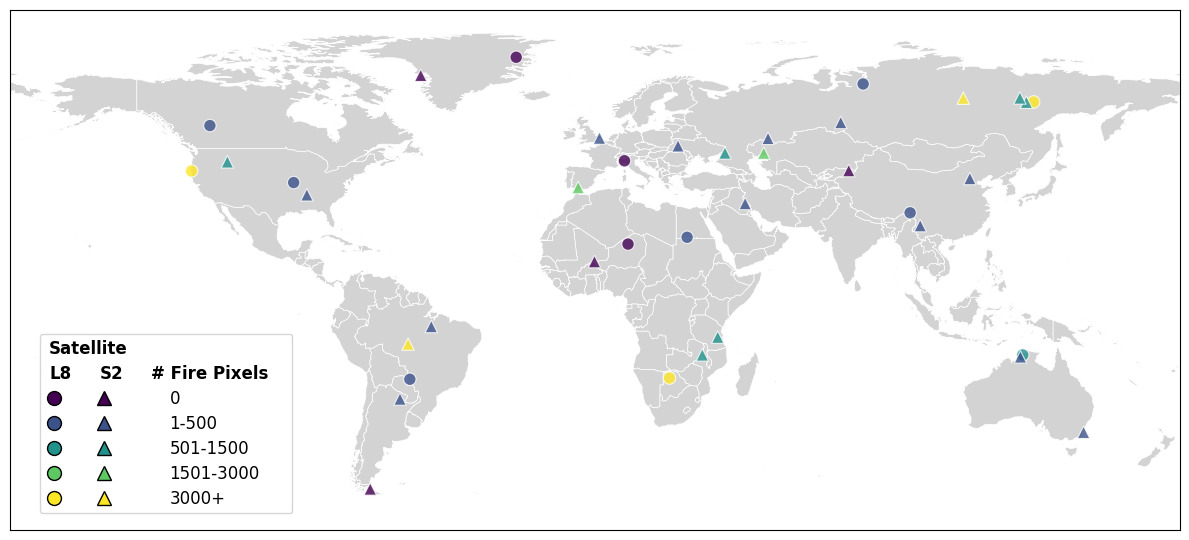}
    \caption{\rev{Global distribution of Landsat-8 (filled circles) and Sentinel-2 (filled triangles) scenes. Colors indicate the number of manually annotated active fire pixels per event, grouped into discrete ranges. Darker tones represent lower fire pixel counts, while lighter tones indicate higher counts.}}
    \label{fig:globe}
\end{figure}

\rev{Fig.~\ref{fig:globe} provides a global overview of the annotated Landsat-8 and Sentinel-2 scenes used in this work, indicating the number of active fire pixels manually labeled in each scene. The spatial distribution of the samples highlights the broad geographic diversity of the datasets considered in this study, covering wildfire events across multiple regions, biomes, and fire regimes.}

Table~\ref{tab:dataset_distribution} summarizes the dataset statistics. Although Sentinel-2 contains substantially more fire patches, the total number of fire pixels is lower than that observed for Landsat-8, with a larger number of smaller fire events, whereas the Landsat-8 dataset includes fewer but larger fires. It is also important to note that the two sensors differ in both ground sampling distance and radiometric quantization.

\begin{table}[ht]
    \centering
    \caption{Summary of the Landsat-8 (L8) and Sentinel-2 (S2) datasets, showing the number of background patches, patches containing fire, and total fire pixels.}
    \label{tab:dataset_distribution}
    \setlength{\tabcolsep}{10pt}
    \renewcommand{\arraystretch}{1.2} 
    
    \begin{tabular}{l r r r}
        \toprule
         \textbf{Satellite} & \textbf{Background} & \textbf{Patches} & \textbf{$\sum$ Act. Fire} \\
                                      & \textbf{Patches}    & \textbf{w/ Fire} & \textbf{Pixels}\\
        \midrule

          Landsat (L8) & 8,944 & 100 & 71,831 \\
          Sentinel (S2) & 11,080 & 386 & 19,274 \\ \hline 
          Both (L8 + S2)  & 20,024 & 486 & 91,105 \\ \hline
    \end{tabular}
\end{table}

As our goal is to explore models capable of handling data from both satellites, most experiments in this section use the combined L8+S2 dataset. The dataset was evaluated under a 5-fold cross-validation protocol, in which three folds were used for training, one for validation, and one for testing. Each fold contains a heterogeneous mixture of Landsat-8 and Sentinel-2 image patches. 
\rev{All image patches were extracted without overlap and assigned unique identifiers, ensuring that no image region is shared between the training, validation, and test sets within a given fold, thereby preventing leakage caused by overlapping image content. Moreover, the Landsat-8 and Sentinel-2 datasets consist of independent acquisitions from different scenes, avoiding duplicated cross-sensor observations during evaluation.}

\begin{figure}
    \centering
    \subfloat[]{
      \includegraphics[width=0.30\linewidth]{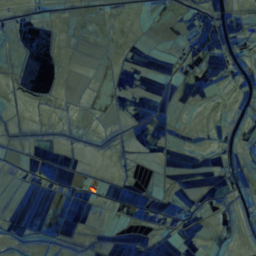} 
      \includegraphics[width=0.30\linewidth]{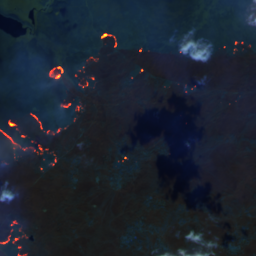} 
      \includegraphics[width=0.30\linewidth]{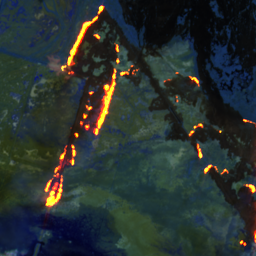}
    }  \vspace{5pt}
    \subfloat[]{
      \includegraphics[width=0.30\linewidth]{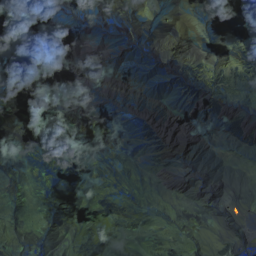} 
      \includegraphics[width=0.30\linewidth]{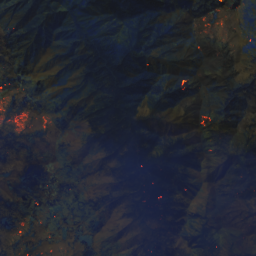}
      \includegraphics[width=0.30\linewidth]{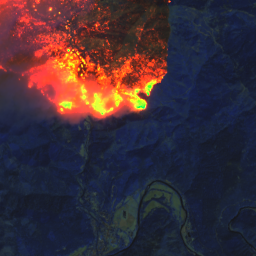}
    }    
    \caption{Image patches with active fire events for Landsat-8 (a), and for Sentinel-2 imagery (b). The images are shown in false-color using the bands $\BandSWIRTwo,\BandSWIROne\ \text{and}\ \BandNIR$ as RGB.}
    \label{fig:fire_samples}
\end{figure}

Background patches are consistently distributed across folds, with approximately 5.3k (L8) and 6.6k (S2) samples in the training sets, and around 1.7–1.8k (L8) and 2.1–2.3k (S2) in validation and testing. Patches containing active fire are relatively scarce but evenly distributed across folds, varying from 55 to 66 (L8) and 213 to 246 (S2) in training, and 17 to 24 (L8) and 60 to 87 (S2) in validation and testing. Nevertheless, the number of active fire pixels within these patches is not controlled and may vary considerably, resulting in a class imbalance. The potential effects of this imbalance are discussed in the Results section. All inputs were independently normalized according to their respective sensor quantization factors. Fig.~\ref{fig:fire_samples} shows examples of active fire occurrences in Landsat-8 and Sentinel-2 imagery, covering small-, medium-, and large-scale events, with both dispersed and spatially concentrated fire patterns.

\section{Results and Discussion}\label{sec:results}

This section is organized into four complementary analyses.
In Section~\ref{sec:res-joint}, we compare variations of the proposed method with a state-of-the-art threshold-based approach (Murphy), two deep learning baselines (U-Net and DAFDM), and a foundation model (\rev{SpectralGPT}), considering the combined L8+S2 dataset. Section~\ref{sec:res-backbone} investigates architectural design choices by varying the deep backbone (U-Net, DAFDM, or \rev{SpectralGPT}) in our architecture. In Section~\ref{sec:res-cross}, we perform a cross-sensor evaluation by testing the proposed model separately on Landsat-8 (L8) and Sentinel-2 (S2) data. Section~\ref{sec:res-learned} analyzes the learned spectral parameters, providing insights into their sensitivity to different index combinations and their role in cross-sensor adaptation.
\revB{Finally, Section~\ref{sec:scene-cross} further investigates cross-region generalization using a stricter scene-level partitioning protocol.} 

\subsection{Multi-Sensor Ablation (L8+S2)}\label{sec:res-joint}

Table~\ref{tab:results_comparison} reports the quantitative evaluation of the proposed method under a 5-fold cross-validation protocol on the aggregated L8$+$S2 testing set. For this round of experiments, we adopt U-Net as the backbone architecture in the deep branch, given its widespread use in active fire detection literature~\cite{Fusioka2024a,Gao2025,Tran2025}. Nevertheless, alternative deep backbones were also investigated within the proposed framework, as discussed in Section~\ref{sec:res-backbone}.

\begin{table}[!htb]
\centering
\caption{Quantitative comparison of active fire segmentation methods on the combined Landsat-8 (L8) and Sentinel-2 (S2) dataset. Metrics are reported as mean $\pm$ standard deviation across 5-folds, with the best values in each column shown in bold. In our framework, D (Deep) and I (Index) refer to the two processing branches, with the letters before and after the slash indicating, respectively, the branches that were optimized in the training stage and the ones used for inference. For instance, DI/I denotes a configuration in which both branches are optimized, whereas only the {\BranchB} branch is used for inference.}
\label{tab:results_comparison}
\renewcommand{\arraystretch}{1.3}
\setlength{\tabcolsep}{2.8pt}

\begin{tabular}{l
                c@{}c  c@{}c
                r@{\hspace{0pt}{\tiny$\pm$}\hspace{0pt}}>{\tiny}r
                r@{\hspace{0pt}{\tiny$\pm$}\hspace{0pt}}>{\tiny}r
                r@{\hspace{0pt}{\tiny$\pm$}\hspace{0pt}}>{\tiny}r}
\toprule
\textbf{Model}
& & 
& &
& \multicolumn{2}{c}{\textbf{$P$ (\%)}} 
& \multicolumn{2}{c}{\textbf{$R$ (\%)}} 
& \multicolumn{2}{c}{\textbf{$F1$ (\%)}} \\

\midrule

Murphy 
&  &  &  & 
& 75.3 & 8  & \textbf{93.0} & 3  & 83.0 & 5 \\

U-Net
&  &  &  & 
& \textbf{89.5} & 8 & 81.3 & 10 & 84.9 & 8 \\

DAFDM
&  &  &  & 
& 86.2 & 8  & 83.2 & 12 & 84.2 & 9 \\

\rev{SpectralGPT}
&  &  &  & 
& 86.9 & 7 & 77.8 & 9 & 81.8 & 7 \\

\midrule
& \multicolumn{2}{c}{\textbf{Train/Val.}} 
& \multicolumn{2}{c}{\textbf{Test}}
& \multicolumn{2}{c}{} 
& \multicolumn{2}{c}{} 
& \multicolumn{2}{c}{} \\

& {\BranchA}\; & \;{\BranchB} & {\BranchA}\; & \;{\BranchB}
& \multicolumn{2}{c}{} & \multicolumn{2}{c}{} & \multicolumn{2}{c}{} \\

Ours (DI/D)
& $\checkmark$ & $\checkmark$ & $\checkmark$ & 
& 86.9 & 8  & 85.4 & 8 & 86.0 & 7 \\

Ours (DI/I)
& $\checkmark$ & $\checkmark$ &  & $\checkmark$
& 87.5 & 10 & 85.1 & 7 & 86.0 & 7 \\

Ours (I/I)
&  & $\checkmark$ & & $\checkmark$ 
& 87.6 & 9  & 85.0 & 7 & 86.0 & 7 \\

\textbf{Ours (DI/DI)}
& $\checkmark$ & $\checkmark$ & $\checkmark$ & $\checkmark$
& 89.0 & 9  & 85.1 & 8 & \textbf{86.8} & 7 \\

\bottomrule
\end{tabular}
\end{table}

In addition to comparisons with threshold-based, deep learning (DL), and foundation model (FM) approaches, we further investigate the proposed framework through a branch-level ablation study. Specifically, although the {\BranchA}~(D) and {\BranchB}~(I) branches are jointly optimized during training on the combined L8+S2 dataset, each branch was also independently analyzed to quantify its individual contribution. 

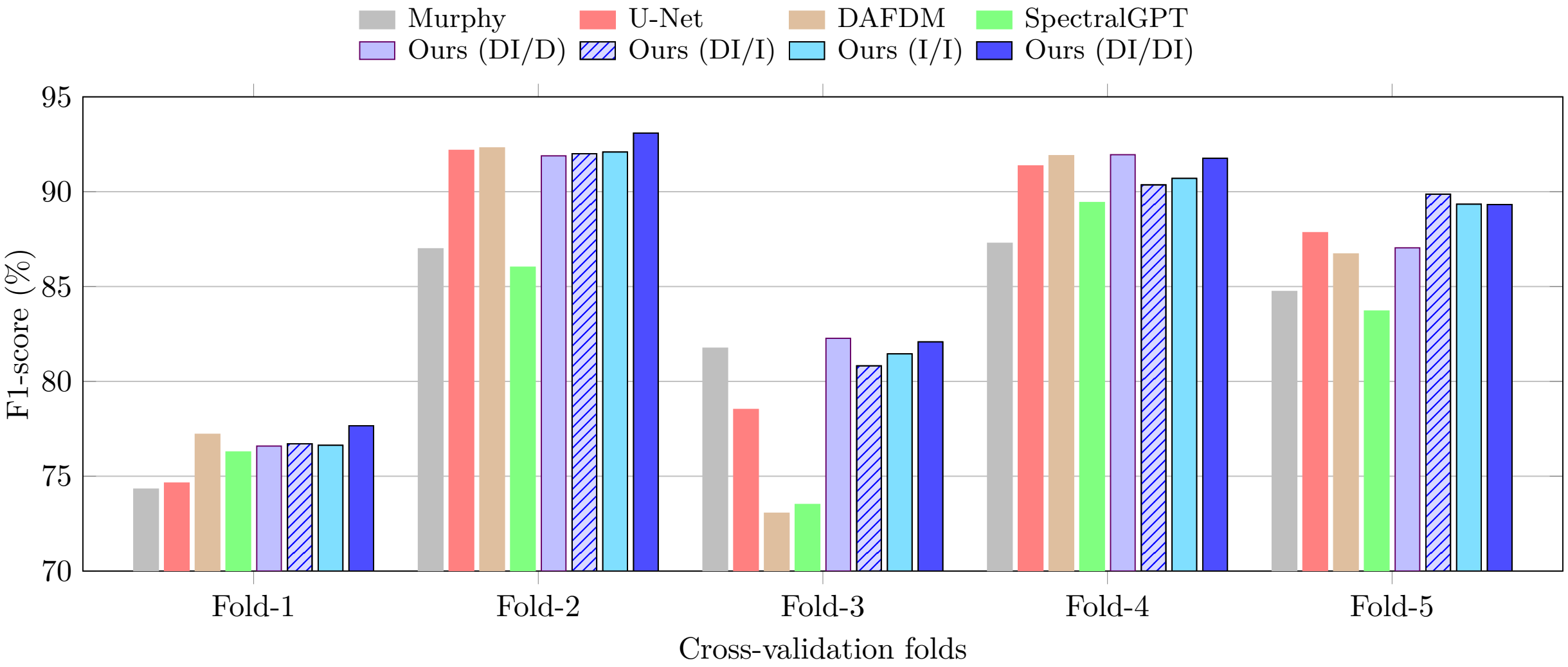
\begin{figure}[!htb]
\hspace{-10pt}
\begin{tikzpicture}[scale=0.9]
\begin{axis}[
    height=7cm,
    width=18.5cm,
    ybar,
    bar width=8.0pt,
    ymin=70,
    ymax=95,
    enlarge x limits=0.15,
    ylabel={F1-score (\%)},
    ylabel style={yshift=-5pt},
    xlabel={Cross-validation folds},
    symbolic x coords={Fold-1, Fold-2, Fold-3, Fold-4, Fold-5},
    xtick=data,
    ytick={70,75,80,85,90,95},
    ymajorgrids=true,
    legend image code/.code={
\draw[#1, fill=#1] (0cm,-0.1cm) rectangle (0.4cm,0.1cm);
},    legend columns=4,
legend image post style={xshift=-3pt},
legend style={
    at={(0.47,1.05)},
    anchor=south,
    draw=none,
    font=\small,
    column sep=3pt,
    cells={anchor=west},
    nodes={inner sep=1pt}
}
]

\addplot+[draw=gray!50,fill=gray!50] coordinates {
(Fold-1,74.32) (Fold-2,86.99) (Fold-3,81.75) (Fold-4,87.28) (Fold-5,84.74)
};

\addplot+[draw=red!50,fill=red!50] coordinates {
(Fold-1,74.64) (Fold-2,92.18) (Fold-3,78.52) (Fold-4,91.36) (Fold-5,87.84)
};

\addplot+[draw=brown!50,fill=brown!50] coordinates {
(Fold-1,77.21) (Fold-2,92.31) (Fold-3,73.05) (Fold-4,91.90) (Fold-5,86.72)
};

\addplot+[draw=green!50,fill=green!50] coordinates {
(Fold-1,76.28) (Fold-2,86.02) (Fold-3,73.51) (Fold-4,89.43) (Fold-5,83.71)
};

\addplot+[fill=blue!25] coordinates {
(Fold-1,76.59) (Fold-2,91.89) (Fold-3,82.27) (Fold-4,91.95) (Fold-5,87.04)
};

\addplot+[draw=black,
fill=blue!15,
postaction={pattern=north east lines},
pattern color=blue] coordinates {
(Fold-1,76.71) (Fold-2,92.00) (Fold-3,80.82) (Fold-4,90.36) (Fold-5,89.87)
};

\addplot+[draw=black,
fill=blue!25!cyan!50,
postaction={},
pattern color=blue] coordinates {
(Fold-1,76.63) (Fold-2,92.09) (Fold-3,81.45) (Fold-4,90.70) (Fold-5,89.34)
};

\addplot+[draw=black,
fill=blue!70,
postaction={},
pattern color=blue] coordinates {
(Fold-1,77.66) (Fold-2,93.09) (Fold-3,82.08) (Fold-4,91.76) (Fold-5,89.32)
};

\legend{
Murphy,
U-Net,
DAFDM,
\rev{SpectralGPT},
Ours (DI/D),
Ours (DI/I),
Ours (I/I),
Ours (DI/DI)
}

\end{axis}
\end{tikzpicture}
\caption{F1-score across individual cross-validation folds for all evaluated methods on the aggregated L8 + S2 dataset.}
\label{fig:perfold}
\end{figure}

The results reveal clear and consistent trends across methods. The threshold-based approach from Murphy et al.~\cite{Murphy2016} exhibits the highest recall (93.0\%), but at the expense of substantially lower precision (75.3\%), reflecting a tendency to yield many false positives. 
U-Net and DAFDM present competitive and balanced performance, with F1-scores of 84.9\% and 84.2\%, respectively, whereas \rev{SpectralGPT} yields a lower 81.8\%. We attribute this behavior to the limited amount of task-specific training data available for fine-tuning the larger foundation model, which may hinder its ability to fully adapt to the spectral characteristics of this application. The relatively large standard deviations are primarily associated with the severe imbalance and heterogeneity of wildfire events across folds, where small variations in the number, size, and intensity of active fire regions can substantially affect pixel-level metrics. This behavior is further analyzed in the fold results presented in Fig.~\ref{fig:perfold}.

The proposed method has consistent improvements over the baselines. When trained together but evaluated independently, both the \BranchB~branch (DI/D) and the \BranchA~branch (DI/I) achieve F1-scores of 86.0\%, but with different precision and recall, highlighting that each component captures complementary aspects of the problem.
Importantly, the full configuration (DI/DI) achieves the best overall performance, with an F1-score of 86.8\%, outperforming all competing methods. Although it does not attain the absolute highest precision or recall individually, it provides the most balanced trade-off.

A particularly noteworthy result is obtained by the (I/I) configuration, in which the isolated {\BranchB} branch is trained independently from scratch. In this setup, threshold parameters are learned solely based on spectral information, without any high-level contextual guidance from the {\BranchA} branch. Despite this isolation, the branch demonstrates strong generalization capability on the studied dataset, achieving an F-score of 86\%, the same figure achieved by the (DI/D) and (DI/I) configurations, which rely on a deep backbone during training.
This underscores the representational capacity of the proposed {\BranchB} branch, while also highlighting its efficiency: it requires only 13 learnable parameters per sensor domain and incurs negligible computational overhead, making it particularly well suited for deployment in resource-constrained environments.

Fig.~\ref{fig:perfold} presents the F1-score for each cross-validation fold across all evaluated methods. The proposed variants consistently outperform competing approaches in every fold, with the (DI/DI) configuration yielding the best overall trade-off, highlighting its robustness to data variability. A consistent performance degradation is observed in Fold-1 and Fold-3 across all methods. These folds exhibit challenging characteristics, including a pronounced imbalance in active fire pixels due to a higher prevalence of small fire patches, often associated with incipient fires or sub-pixel thermal anomalies, as well as increased scene complexity arising from smoke interference and heterogeneous fire regimes, found at regions with different combustion stages and varying intensity levels (e.g., high-intensity flaming, smoldering, and intermediate states).

\begin{figure*}
\centering

\begin{minipage}{0.19\linewidth}
\centering
\footnotesize Image \vspace{-1pt}

\footnotesize Patch \vspace{2pt}

\includegraphics[width=\linewidth]{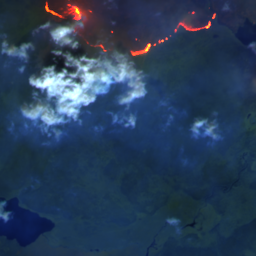}
\end{minipage}
\hspace{-2pt}
\begin{minipage}{0.19\linewidth}
\centering

\footnotesize Manual \vspace{-1pt}

\footnotesize Annotation \vspace{2pt}

\includegraphics[width=\linewidth]{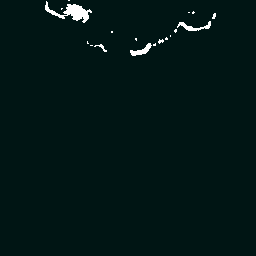}
\end{minipage}
\hspace{-2pt}
\begin{minipage}{0.19\linewidth}
\centering
\footnotesize Murphy  \vspace{0pt}

\scriptsize \texttt{TP}:734, \texttt{FP}:407, \texttt{FN}:18 \vspace{1pt}

\includegraphics[width=\linewidth]{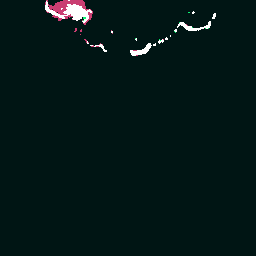}
\end{minipage} 
\hspace{-2pt}
\begin{minipage}{0.19\linewidth}
\centering
\scriptsize U-Net \vspace{0pt}

\scriptsize \texttt{TP}:681, \texttt{FP}:95, \texttt{FN}:71 \vspace{1pt}

\includegraphics[width=\linewidth]{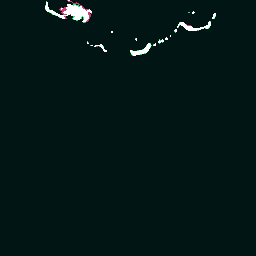}
\end{minipage}
\hspace{-2pt}
\begin{minipage}{0.19\linewidth}
\centering
\scriptsize DAFDM \vspace{0pt}

\scriptsize \texttt{TP}:695, \texttt{FP}:153, \texttt{FN}:57 \vspace{1pt}

\includegraphics[width=\linewidth]{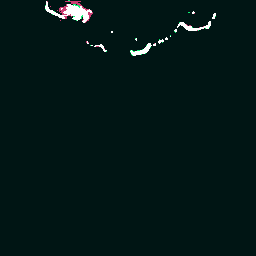}
\end{minipage}

\vspace{5pt}

\begin{minipage}{0.19\linewidth}
\centering
\scriptsize \rev{SpectralGPT} \vspace{0pt}

\scriptsize \texttt{TP}:612, \texttt{FP}:54, \texttt{FN}:140 \vspace{1pt}

\includegraphics[width=\linewidth]{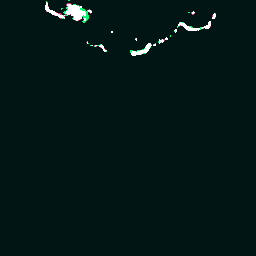}
\end{minipage} \vspace{5pt}
\hspace{-2pt}
\begin{minipage}{0.19\linewidth}
\centering
\scriptsize Ours (DI/D) \vspace{0pt}

\scriptsize \texttt{TP}:679, \texttt{FP}:190, \texttt{FN}:73 \vspace{1pt}

\includegraphics[width=\linewidth]{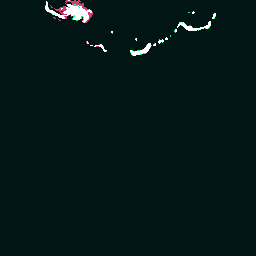}
\end{minipage}
\hspace{-2pt}
\begin{minipage}{0.19\linewidth}
\centering
\scriptsize Ours (DI/I) \vspace{0pt}

\scriptsize \texttt{TP}:709, \texttt{FP}:34, \texttt{FN}:43 \vspace{1pt}

\includegraphics[width=\linewidth]{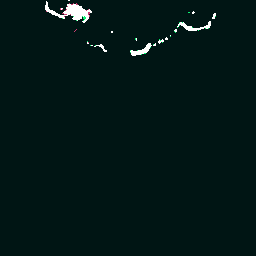}
\end{minipage}
\hspace{-2pt}
\begin{minipage}{0.19\linewidth}
\centering
\scriptsize Ours (I/I) \vspace{0pt}

\scriptsize \texttt{TP}:723, \texttt{FP}:61, \texttt{FN}:29 \vspace{1pt}

\includegraphics[width=\linewidth]{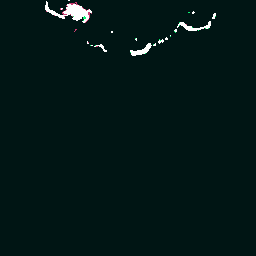}
\end{minipage}
\hspace{-2pt}
\begin{minipage}{0.19\linewidth}
\centering
\scriptsize Ours (DI/DI)  \vspace{0pt}

\scriptsize \texttt{TP}:697, \texttt{FP}:52, \texttt{FN}:55 \vspace{1pt}

\includegraphics[width=\linewidth]{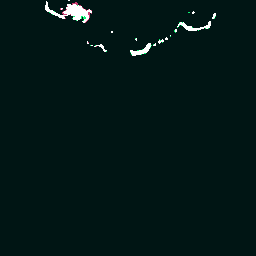}
\end{minipage}

\caption{Qualitative comparison of active fire segmentation on a Landsat test patch. The figure presents the input image, manual annotations, and model predictions, with true positives (TP, white pixels), false positives (FP, \rev{magenta} pixels), and false negatives (FN, \rev{green} pixels) for each method.}
\label{fig:fire_results}
\end{figure*}

Fig.~\ref{fig:fire_results} illustrates qualitative results for a Landsat-8 fire event. These observations are consistent with the quantitative trends reported in Table~\ref{tab:results_comparison}. Murphy achieves high coverage but suffers with over-segmentation, whereas \rev{SpectralGPT} is more conservative, missing a substantial portion of active fire pixels. U-Net and DAFDM lie between these extremes, providing a more balanced trade-off but still exhibiting imprecise boundary delineation. For our method, the (DI/D) configuration emphasizes coverage at the cost of increased over-segmentation, while the (DI/I), (I/I), and (DI/DI) variants achieve a more favorable balance between omission and commission errors, resulting in more accurate and spatially consistent fire delineation. \revB{Furthermore, as observed across our experiments and illustrated in Fig.~5, the main differences between the hybrid DI/DI and index-only I/I configurations occur primarily along active fire boundaries and in peripheral regions. The choice between these configurations may depend on the required segmentation performance and available computational resources. Moreover, as the proposal supports the integration of different deep architectures with the Index branch, as described in Sec.~\ref{sec:res-backbone}, investigating how backbone selection influences the contribution of fusion is a relevant direction for future research.}

\rev{Table~\ref{tab:inference_time} reports the average inference times of the proposed model configurations over the test set using a batch size of 16. The standalone 26-parameter Index Branch (I) performs inference in less than 1.5~ms per batch on the GPU, and less than 4~ms on the CPU. Integrating the Index Branch into the dual-branch model (DI) introduces minimal inference overhead.}

\begin{table}[!htb]
\centering
\caption{\rev{Inference time comparison of the proposed model configurations. Execution times are reported as the mean $\pm$ standard deviation over the entire test set.}}
\label{tab:inference_time}
\rev{
\renewcommand{\arraystretch}{1.2}
\setlength{\tabcolsep}{3pt}
\begin{tabular}{lccc}
\hline
\textbf{Model} & \textbf{Parameters} & \textbf{GPU (ms/batch)} & \textbf{CPU (ms/batch)} \\
\hline
Ours (I/I) & 26 & $1.02 \pm 3.69$ & $3.79 \pm 0.58$ \\
Ours (DI/DI) & 31M + 26 & $111.42 \pm 4.42$ & $1942.39 \pm 101.20$ \\
\hline
\end{tabular}
}
\end{table}

\subsection{Deep Backbone Analysis}\label{sec:res-backbone}

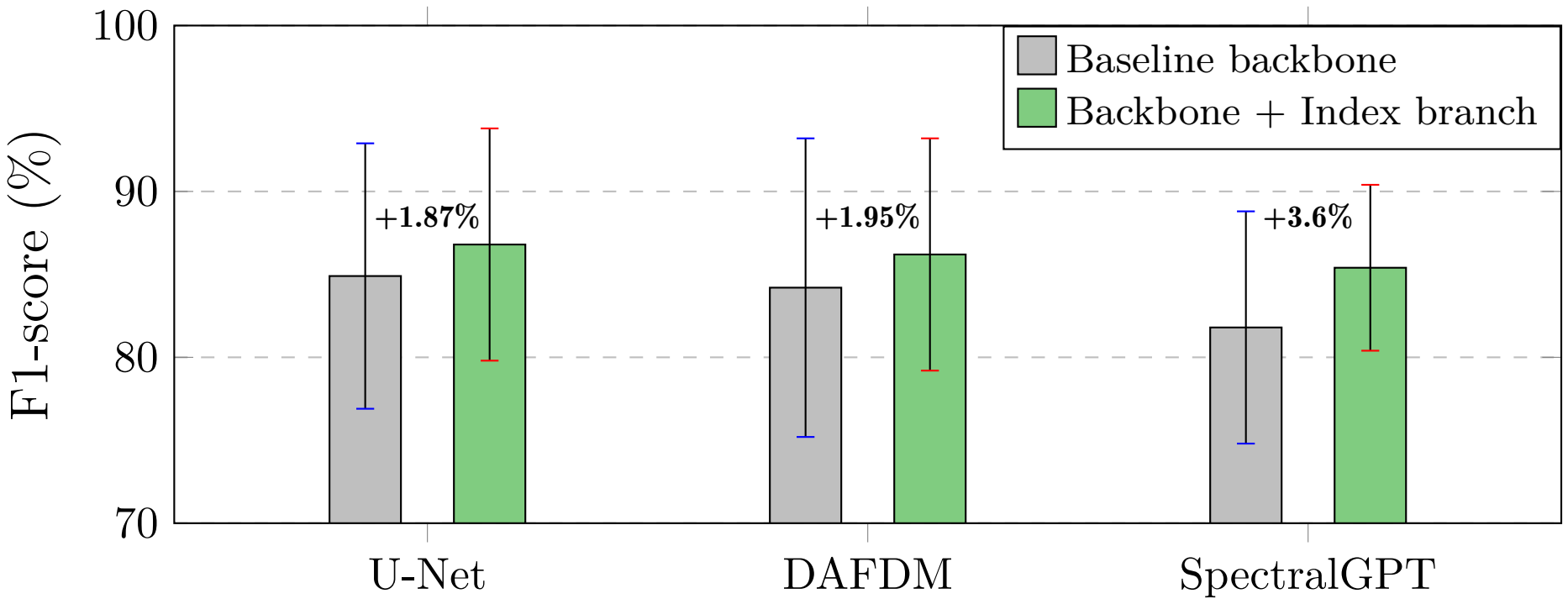
\begin{figure}
    \centering
\begin{tikzpicture}[scale=1.0]
\begin{axis}[
    height=5.5cm,
    width=12.5cm,
    ybar,
    bar width=16pt,
    ymin=70,
    ymax=100,
    enlarge x limits=0.25,
    ylabel={\large F1-score (\%)},
    xtick={0,1,2},
    xticklabels={
        \normalsize U-Net,
        \normalsize DAFDM,
        \normalsize \rev{SpectralGPT}
    },
    legend image code/.code={
    \draw[#1, fill=#1] (0cm,-0.1cm) rectangle (0.3cm,0.2cm);
    },
    legend cell align=left,
    ymajorgrids=true,
    grid style=dashed,
    legend style={at={(1.0,1.0)}, anchor=north east},
]

\addplot+[
    fill=gray!50,
    draw=black
] plot [error bars/.cd, y dir=both, y explicit]
coordinates {
    (-0.05,84.9) +- (0,8)
    (0.95,84.2) +- (0,9)
    (1.95,81.8) +- (0,7)
};
\addlegendentry{\footnotesize Baseline backbone}

\addplot+[
    fill=green!60!black!50,
    draw=black
] plot [error bars/.cd, y dir=both, y explicit]
coordinates {
    (0.05,86.8) +- (0,7)
    (1.05,86.2) +- (0,7)
    (2.05,85.4) +- (0,5)
};
\addlegendentry{\footnotesize Backbone + Index branch}

\node at (axis cs:0,88.5) {\scriptsize \textbf{+1.87\%}};
\node at (axis cs:1,88.5) {\scriptsize \textbf{+1.95\%}};
\node at (axis cs:2,88.5) {\scriptsize \textbf{+3.6\%}};

\end{axis}
\end{tikzpicture}
\caption{F1-score comparison between standalone backbone deep networks and their integration within the proposed DI/DI framework. Results are reported as mean $\pm$ standard deviation over cross-validation folds.}
\label{fig:comp-backbone}
\end{figure}

To investigate whether the proposed framework generalizes across architectures, we replace the U-Net backbone with DAFDM and \rev{SpectralGPT} while keeping the experimental protocol unchanged. All models are evaluated within the same DI/DI configuration, in which the deep backbone operates jointly with the {\BranchB} branch based on spectral indices. Under this setting, consistent performance gains are observed across all backbones, as shown in Fig.~\ref{fig:comp-backbone}. For DAFDM, the F1-score increases from 84.2\% to 86.2\%, while \rev{SpectralGPT} exhibits a larger improvement from 81.8\% to 85.4\%. A similar trend is observed for U-Net, where performance improves from 84.9\% to 86.8\%. The consistency of these improvements indicates that the proposed  combination of deep representations with spectral index-based cues provides complementary information that is not fully captured by the backbone alone.

To assess the reliability of these improvements, we employ a paired Student's t-test with a $95\%$ confidence level ($\alpha = 0.05$). The null hypothesis ($H_0$) postulates no difference in mean performance between the standalone backbone and the hybrid version ($\mu_{diff} = 0$), while the alternative hypothesis ($H_1$) asserts a statistically superior performance for the proposed method ($\mu_{diff} > 0$). \revB{We additionally computed $95\%$ bootstrap confidence intervals using 10,000 resamples of the fold-level paired differences.}

For U-Net, the null hypothesis was rejected ($p=0.018$), \revB{providing statistical evidence} that the inclusion of the {\BranchB} branch provides a consistent F1-Score gain, \revB{with a corresponding confidence interval of $[+0.82,+2.93]$ percentage points, further supporting the statistical significance of the improvement}. Similarly, the alternative hypothesis was \revB{supported} for \rev{SpectralGPT} ($p=0.0425$), \revB{with a confidence interval of $[+0.95,+6.21]$ percentage points}, and the most substantial observed performance improvement ($3.6$ percentage points).

\rev{For DAFDM, the incorporation of {\BranchB} resulted in an average F1-Score improvement of $1.95$ percentage points. However, this gain did not reach the predefined threshold for statistical significance ($p=0.159$), and therefore the null hypothesis cannot be rejected. \revB{This result is consistent with the confidence interval of $[-0.13, +5.32]$ percentage points, which includes zero}. Nevertheless, an examination of the individual cross-validation folds reveals a consistent positive tendency. Specifically, the inclusion of the {\BranchB} branch improved performance in four of the five folds, whereas the remaining fold exhibited only a marginal reduction of less than $1\%$ in F1-Score. Such behavior indicates that the observed improvement is not driven by an isolated fold but instead emerges repeatedly across the majority of evaluated scenarios. Accordingly, the results provide evidence of a positive empirical tendency, while also suggesting that the magnitude of this effect is influenced by the variability inherent to the cross-validation process.}

\subsection{Cross-Sensor Generalization Analysis}\label{sec:res-cross}

Table~\ref{tab:results_cross} presents the cross-sensor evaluation of the proposed method under different training and test subsets. The results reveal consistent and interpretable trends regarding sensor characteristics and data distribution.
\begin{table}[!htb]
\centering
\caption{Cross-sensor evaluation of the proposed DI/DI framework configuration setup across Landsat-8 (L8) and Sentinel-2 (S2) datasets. Models are trained on one or both domains and evaluated on individual or combined test sets. Metrics are reported as mean $\pm$ standard deviation over 5-folds.}
\label{tab:results_cross}
\renewcommand{\arraystretch}{1.2}
\setlength{\tabcolsep}{6pt}
\begin{tabular}{
l
c
c
r@{$\,\pm\,$}>{\scriptsize}r
r@{$\,\pm\,$}>{\scriptsize}r
r@{$\,\pm\,$}>{\scriptsize}r
}
\toprule
\textbf{Model} &
\textbf{Train/Val.} &
\textbf{Test} &
\multicolumn{2}{c}{\textbf{$P$ (\%)}} &
\multicolumn{2}{c}{\textbf{$R$ (\%)}} &
\multicolumn{2}{c}{\textbf{$F1$ (\%)}} \\

\midrule
\multicolumn{9}{l}{\cellcolor{gray!10}\textbf{Ours (DI/DI)}} \\
& L8    & S2    & 51.5 & 26 & 78.3 & 9 & 57.8 & 17 \\
& S2    & L8    & 93.1 & 7 & 68.0 & 10 & 78.1 & 8 \\ \cline{2-9}
& L8+S2 & L8    & 89.6 & 10 & 84.5 & 11 & 86.5 & 8 \\
& L8+S2 & S2    & 88.5 & 4  & 83.1 & 4  & 85.7 & 3 \\ \cline{2-9}
& L8+S2 & L8+S2 & 89.0 & 9  & 85.1 & 8  & 86.8 & 7 \\

\bottomrule

\end{tabular}
\end{table}

The most challenging setting corresponds to training on Landsat-8 and testing on Sentinel-2, yielding a substantially lower F1-score (57.8\%). This behavior is expected due to the domain shift between sensors, particularly the difference in spatial resolution (30~m for L8 versus up to 20~m for S2). Training on lower-resolution imagery limits the model’s ability to learn fine-grained spatial patterns, which are required to accurately delineate fire regions in higher-resolution S2 data. As a result, this configuration leads to under-segmentation and reduced precision.

Conversely, training on S2 and testing on L8 produces significantly better performance (F1 = 78.1\%). This asymmetry is consistent with the notion that models trained on higher-resolution data learn more detailed and transferable representations, which can generalize more effectively to coarser-resolution imagery. Although some spatial detail is lost when transferring to L8, the learned representations remain sufficiently discriminative, leading to a more balanced precision–recall trade-off.

The remaining configurations correspond to joint training on L8+S2, where the model is exposed to both sensor domains simultaneously. In this setting, performance remains consistently high across all test scenarios, achieving F1-scores of 86.5\% (L8), 85.7\% (S2), and 86.8\% (L8+S2). These results indicate that the proposed framework effectively learns \revB{sensor-aware representations}, generalizing for both domains. Notably, evaluating the jointly trained model on L8 alone does not lead to performance degradation, despite the imbalance in the number of patches between datasets. While S2 contains a larger number of fire instances, L8 contributes a substantially higher number of fire pixels overall, which appears sufficient to preserve strong performance in this domain.

Furthermore, the comparable performance across L8 and S2 test sets suggests that the model successfully balances the differing characteristics of each sensor, including spatial resolution and fire distribution patterns. The slightly higher performance observed in the combined L8+S2 evaluation (F1 = 86.8\%) is attributed to the aggregation of predictions across domains and the resulting stabilization effect under the adopted evaluation protocol.

Overall, these findings show that the proposed approach is robust to cross-sensor variability and capable of leveraging complementary information from heterogeneous data sources. The results also highlight the importance of multi-sensor training for achieving consistent performance across domains, particularly in scenarios involving varying spatial resolutions and fire characteristics.

\begin{figure}[!htb]
\centering

\renewcommand{\arraystretch}{1.1}
\setlength{\tabcolsep}{1pt}

\begin{tabular}{c c c c}
\toprule
\textbf{\small Test} &
\textbf{\small Manual} &
\textbf{\small Inference} & 
\textbf{\small Inference} \\ [-0.5em]
\footnotesize (input sample)  &
\textbf{\small Annotation} &
\textbf{\footnotesize Train $\rightarrow$ Test} &
\textbf{\footnotesize Train $\rightarrow$ Test} \\
\midrule


\cellcolor{gray!10}\textbf{S2} & \cellcolor{gray!10}\textbf{S2} & \cellcolor{gray!10}\textbf{L8 $\rightarrow$ S2} & \cellcolor{gray!10}\textbf{L8+S2 $\rightarrow$ S2}\\

\includegraphics[width=0.25\textwidth,
    viewport=0 50 150 200,
    clip]{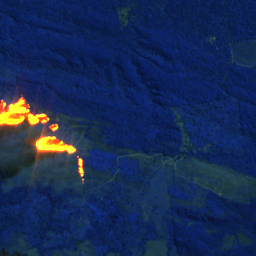}
&
\includegraphics[width=0.25\textwidth,
    viewport=0 50 150 200,
    clip]{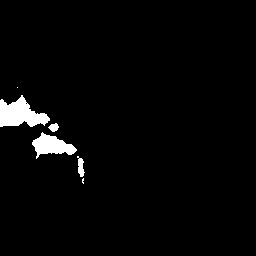}
&
\includegraphics[width=0.25\textwidth,
    viewport=0 50 150 200,
    clip]{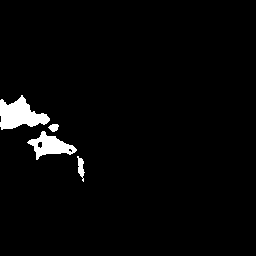}
&
\includegraphics[width=0.25\textwidth,
    viewport=0 50 150 200,
    clip]{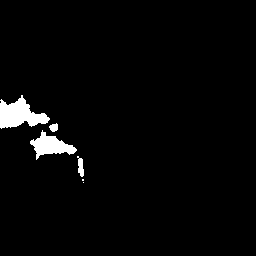}
\\


\cellcolor{gray!10}\textbf{L8} & \cellcolor{gray!10}\textbf{L8} & \cellcolor{gray!10}\textbf{S2 $\rightarrow$ L8} & \cellcolor{gray!10}\textbf{L8+S2 $\rightarrow$ L8}\\

\includegraphics[width=0.25\textwidth,
    viewport=50 0 256 206,
    clip]{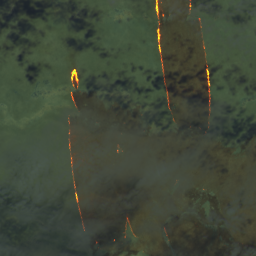}
&
\includegraphics[width=0.25\textwidth,
    viewport=50 0 256 206,
    clip]{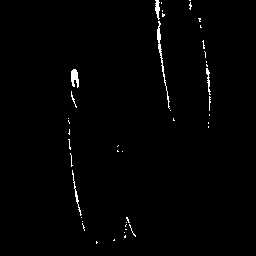}
&
\includegraphics[width=0.25\textwidth,
    viewport=50 0 256 206,
    clip]{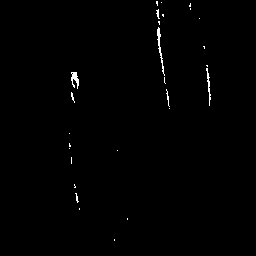}
&
\includegraphics[width=0.25\textwidth,
    viewport=50 0 256 206,
    clip]{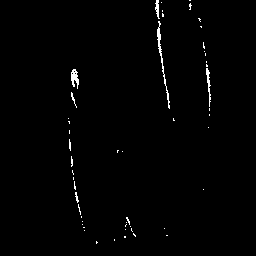}
\\

\end{tabular}
\caption{\rev{Qualitative comparison of cross-sensor generalization results obtained with the proposed DI/DI model. The first row shows a Sentinel-2 (S2) image patch evaluated using models trained on Landsat-8 only ($L8 \rightarrow S2$) and on both sensors ($L8+S2 \rightarrow S2$). The second row presents the analogous experiment for a Landsat-8 image ($S2 \rightarrow L8$ and $L8+S2 \rightarrow L8$).}}

\label{fig:results_cross_imgs}
\end{figure}

\rev{Fig.~\ref{fig:results_cross_imgs} qualitatively illustrates the cross-sensor generalization results summarized in Table~\ref{tab:results_cross}. The first row presents a Sentinel-2 (S2) image patch. When the network is trained exclusively on Landsat-8 data ($L8 \rightarrow S2$), the predicted segmentation overestimates the active fire extent, exhibits imprecise boundary delineation, and fails to detect the highest-intensity fire regions. These shortcomings are consistent with the lower precision and higher recall reported in Table~\ref{tab:results_cross}. In contrast, training with data from both sensors ($L8+S2 \rightarrow S2$) produces a segmentation that closely matches the reference annotation, accurately identifying the most intense fire regions while providing improved boundary delineation.}
\rev{The second row illustrates the cross-generalization results for a Landsat-8 (L8) test patch. When trained exclusively on Sentinel-2 samples ($S2 \rightarrow L8$), the model primarily detects high-intensity fire regions, consistent with the high precision reported in Table~\ref{tab:results_cross}. However, several lower-intensity fire regions remain undetected, resulting in a substantial reduction in recall. In contrast, training on the combined Landsat-8 and Sentinel-2 dataset ($L8+S2 \rightarrow L8$) recovers these missing regions while preserving accurate fire localization and boundary delineation, producing predictions that closely match the reference annotation. Overall, these qualitative examples corroborate the quantitative findings of Table~\ref{tab:results_cross}, demonstrating that joint multi-sensor training improves both the completeness and the spatial fidelity of the predicted fire masks.}

\subsection{\rev{{\BranchB} Branch Ablation Study}}\label{sec:res-learned}

Table~\ref{tab:mean_params} summarizes the parameters learned by the {\BranchB} branch across the 5-fold cross-validation. A systematic analysis reveals that most parameters exhibit consistent yet sensor-dependent convergence patterns, indicating that the model adapts its decision rules to the specific characteristics of each imaging system.
\begin{table}[!htb]
    \centering
    \caption{Comparison of {\BranchB} (I) branch parameters ($\mu \pm \sigma$) across sensor domains and training configurations.}
    \label{tab:mean_params}
    \setlength{\tabcolsep}{3pt} 
    \renewcommand{\arraystretch}{1.2}
    
    \begin{tabular}{l cc cc}
        \toprule
        \multirow{2}{*}{\textbf{Parameter}} & \multicolumn{2}{c}{\textbf{Training: DI (Deep + Index)}} & \multicolumn{2}{c}{\textbf{Training: I (Index only)}} \\
        \cmidrule(lr){2-3} \cmidrule(lr){4-5}
         & \textbf{Landsat-8} & \textbf{Sentinel-2} & \textbf{Landsat-8} & \textbf{Sentinel-2} \\
        \midrule
        
        \multicolumn{5}{l}{\cellcolor{gray!10}\textit{\textbf{Thresholds ($\theta$)}}} \\
        $\theta_{\STGI}$  & 0.102 $\pm$ 0.006 & 0.110 $\pm$ 0.011 & 0.105 $\pm$ 0.005 & 0.102 $\pm$ 0.017 \\
        $\theta_{\ACST}$   & 0.109 $\pm$ 0.012 & 0.071 $\pm$ 0.006 & 0.110 $\pm$ 0.009 & 0.074 $\pm$ 0.004 \\
        $\theta_{\SAI}$  & 0.318 $\pm$ 0.031 & 0.555 $\pm$ 0.011 & 0.327 $\pm$ 0.029 & 0.544 $\pm$ 0.004 \\
        $\theta_{\SATI}$ & 0.213 $\pm$ 0.011 & 0.447 $\pm$ 0.017 & 0.217 $\pm$ 0.011 & 0.454 $\pm$ 0.021 \\
        
        \midrule
        \multicolumn{5}{l}{\cellcolor{gray!10}\textit{\textbf{Weights ($\Weights$)}}} \\
        $\Weights_{\STGI}$ & 0.666 $\pm$ 0.051 & 0.494 $\pm$ 0.023 & 0.681 $\pm$ 0.035 & 0.521 $\pm$ 0.023 \\
        $\Weights_{\ACST}$ & 0.702 $\pm$ 0.050 & 0.748 $\pm$ 0.035 & 0.723 $\pm$ 0.054 & 0.737 $\pm$ 0.036 \\
        $\Weights_{\SAI}$  & 0.415 $\pm$ 0.061 & 0.437 $\pm$ 0.019 & 0.427 $\pm$ 0.066 & 0.444 $\pm$ 0.018 \\
        $\Weights_{\SATI}$ & 0.605 $\pm$ 0.059 & 1.001 $\pm$ 0.019 & 0.592 $\pm$ 0.053 & 0.981 $\pm$ 0.017 \\
        
        \midrule
        \multicolumn{5}{l}{\cellcolor{gray!10}\textit{\textbf{{\SATI} parameters}}} \\
        $\alpha_{\SATI}$  & 3.080 $\pm$ 0.125 & 2.332 $\pm$ 0.072 & 3.037 $\pm$ 0.101 & 2.436 $\pm$ 0.108 \\
        $\beta_{\SATI}$ & 0.814 $\pm$ 0.025 & 0.516 $\pm$ 0.032 & 0.808 $\pm$ 0.015 & 0.517 $\pm$ 0.029 \\
        
        \midrule
        \multicolumn{5}{l}{\cellcolor{gray!10}\textit{\textbf{Calibration parameters}}} \\
        $\AdjustmentMaskSlope$ & 11.35 $\pm$ 0.14 & 11.66 $\pm$ 0.36 & 11.46 $\pm$ 0.15 & 11.96 $\pm$ 0.36 \\
        $\gamma$ & 8.87 $\pm$ 0.29 & 8.87 $\pm$ 0.27 & 8.60 $\pm$ 0.37 & 8.59 $\pm$ 0.29 \\
        $\delta$ & 1.69 $\pm$ 0.06 & 1.95 $\pm$ 0.03 & 1.70 $\pm$ 0.06 & 1.96 $\pm$ 0.03 \\
        \bottomrule
    \end{tabular}
\end{table}

An important observation is the strong agreement between the parameters learned in the joint configuration (DI) and those obtained when training the {\BranchB} branch independently (I). Across all parameters, both the mean values and their variability remain closely aligned. This consistency indicates that the optimization of the {\BranchB} branch is substantially decoupled from the semantic backbone, and that it converges to stable and meaningful solutions driven primarily by the spectral information.

On the other hand, the learned thresholds associated with $\theta_{\SAI}$ and $\theta_{\SATI}$ differ substantially between Landsat-8 and Sentinel-2, whereas $\theta_{\STGI}$ remains comparatively stable. This suggests that certain indices are more sensitive to sensor-specific radiometric properties, requiring distinct operating points across domains. A similar trend is observed in the {\SATI} parameters, where $\beta_{\SATI}$ assumes significantly different values for each sensor, further supporting the presence of domain-specific scaling effects.

The aggregation weights provide additional insight into how these indices are combined. For Landsat-8, the weights are relatively evenly distributed, indicating that the decision process relies on a complementary combination of multiple indices. In contrast, Sentinel-2 exhibits a pronounced dominance of $\Weights_{\SATI}$, suggesting that this index alone captures a substantial portion of the discriminative signal in this domain. This shift in weighting highlights that the relative contribution of each index is not fixed, but instead adaptively determined based on the sensor characteristics.

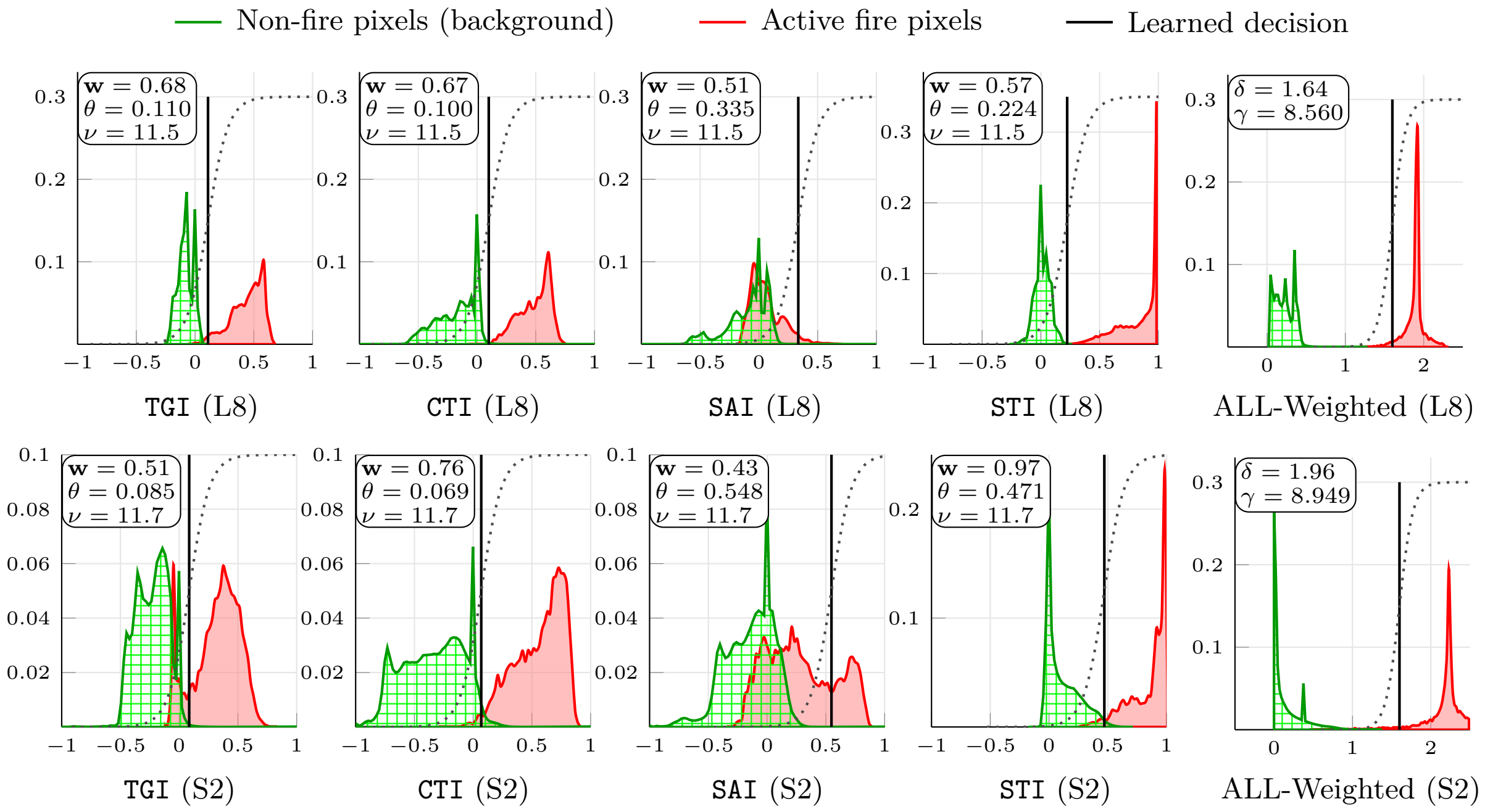
\begin{figure*}[!htb]
  \centering
  \begin{tikzpicture}
\node at (0,0) {
\begin{tikzpicture}
\small
\matrix[column sep=8pt] {    
    \draw[green!60!black, thick] (0,0) -- (0.5,0); &
    \hspace{-7pt} \node{Non-fire pixels (background)}; &
    \draw[red, thick] (0,0) -- (0.5,0); &
    \hspace{-7pt} \node{Active fire pixels}; &
    \draw[black, thick] (0,0) -- (0.5,0); &
    \hspace{-7pt} \node{Learned decision}; \\
};
\end{tikzpicture}
};
\end{tikzpicture}

\begin{tikzpicture} 

\begin{axis}[
    font=\tiny,
    width=4.1cm,
    height=4.5cm,
    xmin=-1, xmax=1,
    ymin=0,
    grid=both,
    grid style={gray!20},
    axis x line*=bottom,
    axis y line*=left,
    legend style={
        at={(1.05,1.18)},
        cells={anchor=west},
        draw=none,
        fill=none,
    },   
    legend columns=3,
    yticklabel style={
        /pgf/number format/fixed,
        /pgf/number format/precision=3
    },
    yticklabel={
        \ifdim\tick pt=0pt
        \else
            \pgfmathprintnumber{\tick}
        \fi
    },
    legend image code/.code={
        \draw[#1] (0cm,0cm) -- (0.3cm,0cm);
    }
]

\addplot[
    red,
    thick,
    smooth,
    fill=red!50,
    fill opacity=0.5,
    draw opacity=1,
    x filter/.code={
        \edef\tempa{\thisrow{class}}
        \def\tempb{fire}
        \ifx\tempa\tempb\else
            \def\pgfmathresult{nan}
        \fi
    },
    y filter/.code={
        \ifdim\thisrow{density} pt=0pt
            \def\pgfmathresult{nan}
        \fi
    },
] table[
    col sep=comma,
    x=bin_center,
    y=density
] {files/CSVs/TGI-L8.csv} \closedcycle;

\addplot[
    green!60!black,
    thick,
    fill=green!50,
    fill opacity=2.0,
    draw opacity=1,    
    pattern=grid,
    pattern color=green,
    area style,
    x filter/.code={
        \edef\tempa{\thisrow{class}}
        \def\tempb{bg}
        \ifx\tempa\tempb\else
            \def\pgfmathresult{nan}
        \fi
    },
    y filter/.code={
        \ifdim\thisrow{density} pt=0pt
            \def\pgfmathresult{nan}
        \fi
    },
] table[
    col sep=comma,
    x=bin_center,
    y=density
] {files/CSVs/TGI-L8.csv} \closedcycle;

\pgfmathsetmacro{\threshold}{0.11}
\pgfmathsetmacro{\Kappa}{11.5}
\pgfmathsetmacro{\scale}{0.3}

\addplot[
    black,
    thick,
] coordinates {(\threshold,0) (\threshold,\scale)};

\addplot[
    black!70,
    dotted,
    thick,
    domain=\threshold-1:\threshold+1,
    samples=200,
] {\scale * (1/(1 + exp(-\Kappa*(x - \threshold))))};

\node[
    draw,
    fill=white,
    rounded corners,
    align=left,
    font=\scriptsize,
    anchor=north west,
    inner sep=1.5pt,
] at (rel axis cs:0,1) {
$\Weights = 0.68$\\[-0.8pt]
$\theta = 0.110$\\[-0.8pt]
$\AdjustmentMaskSlope = 11.5$
};
\end{axis} 
\node[
    anchor=north,
    font=\scriptsize
] at (current bounding box.south) {\small \;\;\;\;\;\;{\STGI} (L8)};
\end{tikzpicture} \hspace{-14pt} 
\begin{tikzpicture} 

\begin{axis}[
    font=\tiny,
    width=4.1cm,
    height=4.5cm,
    xmin=-1, xmax=1,
    ymin=0,
    grid=both,
    grid style={gray!20},
    axis x line*=bottom,
    axis y line*=left,
    legend style={
        at={(1.05,1.18)},
        cells={anchor=west},
        draw=none,
        fill=none,
    },   
    legend columns=3,
    yticklabel style={
        /pgf/number format/fixed,
        /pgf/number format/precision=3
    },
    yticklabel={
        \ifdim\tick pt=0pt
        \else
            \pgfmathprintnumber{\tick}
        \fi
    },
    legend image code/.code={
        \draw[#1] (0cm,0cm) -- (0.3cm,0cm);
    }
]

\addplot[
    red,
    thick,
    smooth,
    fill=red!50,
    fill opacity=0.5,
    draw opacity=1,
    x filter/.code={
        \edef\tempa{\thisrow{class}}
        \def\tempb{fire}
        \ifx\tempa\tempb\else
            \def\pgfmathresult{nan}
        \fi
    },
    y filter/.code={
        \ifdim\thisrow{density} pt=0pt
            \def\pgfmathresult{nan}
        \fi
    },
] table[
    col sep=comma,
    x=bin_center,
    y=density
] {files/CSVs/CTI-L8.csv} \closedcycle;

\addplot[
    green!60!black,
    thick,
    fill=green!50,
    fill opacity=2.0,
    draw opacity=1,    
    pattern=grid,
    pattern color=green,
    area style,
    x filter/.code={
        \edef\tempa{\thisrow{class}}
        \def\tempb{bg}
        \ifx\tempa\tempb\else
            \def\pgfmathresult{nan}
        \fi
    },
    y filter/.code={
        \ifdim\thisrow{density} pt=0pt
            \def\pgfmathresult{nan}
        \fi
    },
] table[
    col sep=comma,
    x=bin_center,
    y=density
] {files/CSVs/CTI-L8.csv} \closedcycle;

\pgfmathsetmacro{\threshold}{0.100}
\pgfmathsetmacro{\Kappa}{11.5}
\pgfmathsetmacro{\scale}{0.3}

\addplot[
    black,
    thick,
] coordinates {(\threshold,0) (\threshold,\scale)};

\addplot[
    black!70,
    dotted,
    thick,
    domain=\threshold-1:\threshold+1,
    samples=200,
] {\scale * (1/(1 + exp(-\Kappa*(x - \threshold))))};

\node[
    draw,
    fill=white,
    rounded corners,
    align=left,
    font=\scriptsize,
    anchor=north west,
    inner sep=1.5pt,
] at (rel axis cs:0,1) {
$\Weights = 0.67$\\[-0.8pt]
$\theta = 0.100$\\[-0.8pt]
$\AdjustmentMaskSlope = 11.5$
};
\end{axis} 
\node[
    anchor=north,
    font=\scriptsize
] at (current bounding box.south) {\small \;\;\;\;\;\;{\ACST} (L8)};
\end{tikzpicture} \hspace{-14pt} 
\begin{tikzpicture} 

\begin{axis}[
    font=\tiny,
     width=4.1cm,
    height=4.5cm,
    xmin=-1, xmax=1,
    ymin=0,
    grid=both,
    grid style={gray!20},
    axis x line*=bottom,
    axis y line*=left,
    legend style={
        at={(1.05,1.18)},
        cells={anchor=west},
        draw=none,
        fill=none,
    },   
    legend columns=3,
    yticklabel style={
        /pgf/number format/fixed,
        /pgf/number format/precision=3
    },
    yticklabel={
        \ifdim\tick pt=0pt
        \else
            \pgfmathprintnumber{\tick}
        \fi
    },
    legend image code/.code={
        \draw[#1] (0cm,0cm) -- (0.3cm,0cm);
    }
]

\addplot[
    red,
    thick,
    smooth,
    fill=red!50,
    fill opacity=0.5,
    draw opacity=1,
    x filter/.code={
        \edef\tempa{\thisrow{class}}
        \def\tempb{fire}
        \ifx\tempa\tempb\else
            \def\pgfmathresult{nan}
        \fi
    },
    y filter/.code={
        \ifdim\thisrow{density} pt=0pt
            \def\pgfmathresult{nan}
        \fi
    },
] table[
    col sep=comma,
    x=bin_center,
    y=density
] {files/CSVs/SAI-L8.csv} \closedcycle;

\addplot[
    green!60!black,
    thick,
    fill=green!50,
    fill opacity=2.0,
    draw opacity=1,    
    pattern=grid,
    pattern color=green,
    area style,
    x filter/.code={
        \edef\tempa{\thisrow{class}}
        \def\tempb{bg}
        \ifx\tempa\tempb\else
            \def\pgfmathresult{nan}
        \fi
    },
    y filter/.code={
        \ifdim\thisrow{density} pt=0pt
            \def\pgfmathresult{nan}
        \fi
    },
] table[
    col sep=comma,
    x=bin_center,
    y=density
] {files/CSVs/SAI-L8.csv} \closedcycle;

\pgfmathsetmacro{\threshold}{0.335}
\pgfmathsetmacro{\Kappa}{11.5}
\pgfmathsetmacro{\scale}{0.3}

\addplot[
    black,
    thick,
] coordinates {(\threshold,0) (\threshold,\scale)};

\addplot[
    black!70,
    dotted,
    thick,
    domain=\threshold-1:\threshold+1,
    samples=200,
] {\scale * (1/(1 + exp(-\Kappa*(x - \threshold))))};

\node[
    draw,
    fill=white,
    rounded corners,
    align=left,
    font=\scriptsize,
    anchor=north west,
    inner sep=1.5pt,
] at (rel axis cs:0,1) {
$\Weights = 0.51$\\[-0.8pt]
$\theta = 0.335$\\[-0.8pt]
$\AdjustmentMaskSlope = 11.5$
};
\end{axis} 
\node[
    anchor=north,
    font=\scriptsize
] at (current bounding box.south) {\small \;\;\;\;\;\;{\SAI} (L8)};
\end{tikzpicture} \hspace{-14pt} 
\begin{tikzpicture} 

\begin{axis}[
    font=\tiny,
     width=4.1cm,
    height=4.5cm,
    xmin=-1, xmax=1,
    ymin=0,
    grid=both,
    grid style={gray!20},
    axis x line*=bottom,
    axis y line*=left,
    legend style={
        at={(1.05,1.18)},
        cells={anchor=west},
        draw=none,
        fill=none,
    },   
    legend columns=3,
    yticklabel style={
        /pgf/number format/fixed,
        /pgf/number format/precision=3
    },
    yticklabel={
        \ifdim\tick pt=0pt
        \else
            \pgfmathprintnumber{\tick}
        \fi
    },
    legend image code/.code={
        \draw[#1] (0cm,0cm) -- (0.3cm,0cm);
    }
]

\addplot[
    red,
    thick,
    smooth,
    fill=red!50,
    fill opacity=0.5,
    draw opacity=1,
    x filter/.code={
        \edef\tempa{\thisrow{class}}
        \def\tempb{fire}
        \ifx\tempa\tempb\else
            \def\pgfmathresult{nan}
        \fi
    },
    y filter/.code={
        \ifdim\thisrow{density} pt=0pt
            \def\pgfmathresult{nan}
        \fi
    },
] table[
    col sep=comma,
    x=bin_center,
    y=density
] {files/CSVs/STI-L8.csv} \closedcycle;

\addplot[
    green!60!black,
    thick,
    fill=green!50,
    fill opacity=2.0,
    draw opacity=1,    
    pattern=grid,
    pattern color=green,
    area style,
    x filter/.code={
        \edef\tempa{\thisrow{class}}
        \def\tempb{bg}
        \ifx\tempa\tempb\else
            \def\pgfmathresult{nan}
        \fi
    },
    y filter/.code={
        \ifdim\thisrow{density} pt=0pt
            \def\pgfmathresult{nan}
        \fi
    },
] table[
    col sep=comma,
    x=bin_center,
    y=density
] {files/CSVs/STI-L8.csv} \closedcycle;

\pgfmathsetmacro{\threshold}{0.224}
\pgfmathsetmacro{\Kappa}{11.5}
\pgfmathsetmacro{\scale}{0.35}

\addplot[
    black,
    thick,
] coordinates {(\threshold,0) (\threshold,\scale)};

\addplot[
    black!70,
    dotted,
    thick,
    domain=\threshold-1:\threshold+1,
    samples=200,
] {\scale * (1/(1 + exp(-\Kappa*(x - \threshold))))};

\node[
    draw,
    fill=white,
    rounded corners,
    align=left,
    font=\scriptsize,
    anchor=north west,
    inner sep=1.5pt,
] at (rel axis cs:0,1) {
$\Weights = 0.57$\\[-0.8pt]
$\theta = 0.224$\\[-0.8pt]
$\AdjustmentMaskSlope = 11.5$
};
\end{axis} 
\node[
    anchor=north,
    font=\scriptsize
] at (current bounding box.south) {\small \;\;\;\;\;\;{\SATI} (L8)};
\end{tikzpicture} \hspace{-14pt} 
\begin{tikzpicture} 

\begin{axis}[
    font=\tiny,
     width=4.1cm,
    height=4.5cm,
    xmin=-0.5, xmax=2.5,
    ymin=0,
    grid=both,
    grid style={gray!20},
    axis x line*=bottom,
    axis y line*=left,
    legend style={
        at={(1.05,1.18)},
        cells={anchor=west},
        draw=none,
        fill=none,
    },   
    legend columns=3,
    yticklabel style={
        /pgf/number format/fixed,
        /pgf/number format/precision=3
    },
    yticklabel={
        \ifdim\tick pt=0pt
        \else
            \pgfmathprintnumber{\tick}
        \fi
    },
    legend image code/.code={
        \draw[#1] (0cm,0cm) -- (0.3cm,0cm);
    }
]

\addplot[
    red,
    thick,
    smooth,
    fill=red!50,
    fill opacity=0.5,
    draw opacity=1,
    x filter/.code={
        \edef\tempa{\thisrow{class}}
        \def\tempb{fire}
        \ifx\tempa\tempb\else
            \def\pgfmathresult{nan}
        \fi
    },
    y filter/.code={
        \ifdim\thisrow{density} pt=0pt
            \def\pgfmathresult{nan}
        \fi
    },
] table[
    col sep=comma,
    x=bin_center,
    y=density
] {files/CSVs/consensus-L8.csv} \closedcycle;

\addplot[
    green!60!black,
    thick,
    fill=green!50,
    fill opacity=2.0,
    draw opacity=1,    
    pattern=grid,
    pattern color=green,
    area style,
    x filter/.code={
        \edef\tempa{\thisrow{class}}
        \def\tempb{bg}
        \ifx\tempa\tempb\else
            \def\pgfmathresult{nan}
        \fi
    },
    y filter/.code={
        \ifdim\thisrow{density} pt=0pt
            \def\pgfmathresult{nan}
        \fi
    },
] table[
    col sep=comma,
    x=bin_center,
    y=density
] {files/CSVs/consensus-L8.csv} \closedcycle;

\pgfmathsetmacro{\threshold}{1.6}
\pgfmathsetmacro{\Kappa}{11.5}
\pgfmathsetmacro{\scale}{0.3}

\addplot[
    black,
    thick,
] coordinates {(\threshold,0) (\threshold,\scale)};

\addplot[
    black!70,
    dotted,
    thick,
    domain=\threshold-1:\threshold+1,
    samples=200,
] {\scale * (1/(1 + exp(-\Kappa*(x - \threshold))))};

\node[
    draw,
    fill=white,
    rounded corners,
    align=left,
    font=\scriptsize,
    anchor=north west,
    inner sep=1.5pt,
] at (rel axis cs:0,1) {
$\delta = 1.64$\\[-0.8pt]
$\gamma = 8.560$
};
\end{axis} 
\node[
    anchor=north,
    font=\scriptsize
] at (current bounding box.south) {\small \;\;\;\;\;\;{ALL-Weighted} (L8)};
\end{tikzpicture}


\hspace{-10pt}
\begin{tikzpicture} 

\begin{axis}[
    font=\tiny,
     width=4.1cm,
    height=4.5cm,
    xmin=-1, xmax=1,
    ymin=0, ymax=0.1,
    grid=both,
    grid style={gray!20},
    axis x line*=bottom,
    axis y line*=left,
    legend style={
        at={(1.05,1.18)},
        cells={anchor=west},
        draw=none,
        fill=none,
    },   
    legend columns=3,
    yticklabel style={
        /pgf/number format/fixed,
        /pgf/number format/precision=3
    },
    yticklabel={
        \ifdim\tick pt=0pt
        \else
            \pgfmathprintnumber{\tick}
        \fi
    },
    legend image code/.code={
        \draw[#1] (0cm,0cm) -- (0.3cm,0cm);
    }
]

\addplot[
    red,
    thick,
    smooth,
    fill=red!50,
    fill opacity=0.5,
    draw opacity=1,
    x filter/.code={
        \edef\tempa{\thisrow{class}}
        \def\tempb{fire}
        \ifx\tempa\tempb\else
            \def\pgfmathresult{nan}
        \fi
    },
    y filter/.code={
        \ifdim\thisrow{density} pt=0pt
            \def\pgfmathresult{nan}
        \fi
    },
] table[
    col sep=comma,
    x=bin_center,
    y=density
] {files/CSVs/TGI-S2.csv} \closedcycle;

\addplot[
    green!60!black,
    thick,
    fill=green!50,
    fill opacity=2.0,
    draw opacity=1,    
    pattern=grid,
    pattern color=green,
    area style,
    x filter/.code={
        \edef\tempa{\thisrow{class}}
        \def\tempb{bg}
        \ifx\tempa\tempb\else
            \def\pgfmathresult{nan}
        \fi
    },
    y filter/.code={
        \ifdim\thisrow{density} pt=0pt
            \def\pgfmathresult{nan}
        \fi
    },
] table[
    col sep=comma,
    x=bin_center,
    y=density
] {files/CSVs/TGI-S2.csv} \closedcycle;

\pgfmathsetmacro{\threshold}{0.085}
\pgfmathsetmacro{\Kappa}{11.5}
\pgfmathsetmacro{\scale}{0.1}

\addplot[
    black,
    thick,
] coordinates {(\threshold,0) (\threshold,\scale)};

\addplot[
    black!70,
    dotted,
    thick,
    domain=\threshold-1:\threshold+1,
    samples=200,
] {\scale * (1/(1 + exp(-\Kappa*(x - \threshold))))};

\node[
    draw,
    fill=white,
    rounded corners,
    align=left,
    font=\scriptsize,
    anchor=north west,
    inner sep=1.5pt,
] at (rel axis cs:0,1) {
$\Weights = 0.51$\\[-0.8pt]
$\theta = 0.085$\\[-0.8pt]
$\AdjustmentMaskSlope = 11.7$
};
\end{axis} 
\node[
    anchor=north,
    font=\scriptsize
] at (current bounding box.south) {\small \;\;\;\;\;\;{\STGI} (S2)};
\end{tikzpicture} \hspace{-14pt} 
\begin{tikzpicture} 

\begin{axis}[
    font=\tiny,
     width=4.1cm,
    height=4.5cm,
    xmin=-1, xmax=1,
    ymin=0, ymax=0.1,
    grid=both,
    grid style={gray!20},
    axis x line*=bottom,
    axis y line*=left,
    legend style={
        at={(1.05,1.18)},
        cells={anchor=west},
        draw=none,
        fill=none,
    },   
    legend columns=3,
    yticklabel style={
        /pgf/number format/fixed,
        /pgf/number format/precision=3
    },
    yticklabel={
        \ifdim\tick pt=0pt
        \else
            \pgfmathprintnumber{\tick}
        \fi
    },
    legend image code/.code={
        \draw[#1] (0cm,0cm) -- (0.3cm,0cm);
    }
]

\addplot[
    red,
    thick,
    smooth,
    fill=red!50,
    fill opacity=0.5,
    draw opacity=1,
    x filter/.code={
        \edef\tempa{\thisrow{class}}
        \def\tempb{fire}
        \ifx\tempa\tempb\else
            \def\pgfmathresult{nan}
        \fi
    },
    y filter/.code={
        \ifdim\thisrow{density} pt=0pt
            \def\pgfmathresult{nan}
        \fi
    },
] table[
    col sep=comma,
    x=bin_center,
    y=density
] {files/CSVs/CTI-S2.csv} \closedcycle;

\addplot[
    green!60!black,
    thick,
    fill=green!50,
    fill opacity=2.0,
    draw opacity=1,    
    pattern=grid,
    pattern color=green,
    area style,
    x filter/.code={
        \edef\tempa{\thisrow{class}}
        \def\tempb{bg}
        \ifx\tempa\tempb\else
            \def\pgfmathresult{nan}
        \fi
    },
    y filter/.code={
        \ifdim\thisrow{density} pt=0pt
            \def\pgfmathresult{nan}
        \fi
    },
] table[
    col sep=comma,
    x=bin_center,
    y=density
] {files/CSVs/CTI-S2.csv} \closedcycle;

\pgfmathsetmacro{\threshold}{0.069}
\pgfmathsetmacro{\Kappa}{11.5}
\pgfmathsetmacro{\scale}{0.1}

\addplot[
    black,
    thick,
] coordinates {(\threshold,0) (\threshold,\scale)};

\addplot[
    black!70,
    dotted,
    thick,
    domain=\threshold-1:\threshold+1,
    samples=200,
] {\scale * (1/(1 + exp(-\Kappa*(x - \threshold))))};

\node[
    draw,
    fill=white,
    rounded corners,
    align=left,
    font=\scriptsize,
    anchor=north west,
    inner sep=1.5pt,
] at (rel axis cs:0,1) {
$\Weights = 0.76$\\[-0.8pt]
$\theta = 0.069$\\[-0.8pt]
$\AdjustmentMaskSlope = 11.7$
};
\end{axis} 
\node[
    anchor=north,
    font=\scriptsize
] at (current bounding box.south) {\small \;\;\;\;\;\;{\ACST} (S2)};
\end{tikzpicture} \hspace{-14pt} 
\begin{tikzpicture} 

\begin{axis}[
    font=\tiny,
     width=4.1cm,
    height=4.5cm,
    xmin=-1, xmax=1,
    ymin=0, ymax=0.1,
    grid=both,
    grid style={gray!20},
    axis x line*=bottom,
    axis y line*=left,
    legend style={
        at={(1.05,1.18)},
        cells={anchor=west},
        draw=none,
        fill=none,
    },   
    legend columns=3,
    yticklabel style={
        /pgf/number format/fixed,
        /pgf/number format/precision=3
    },
    yticklabel={
        \ifdim\tick pt=0pt
        \else
            \pgfmathprintnumber{\tick}
        \fi
    },
    legend image code/.code={
        \draw[#1] (0cm,0cm) -- (0.3cm,0cm);
    }
]

\addplot[
    red,
    thick,
    smooth,
    fill=red!50,
    fill opacity=0.5,
    draw opacity=1,
    x filter/.code={
        \edef\tempa{\thisrow{class}}
        \def\tempb{fire}
        \ifx\tempa\tempb\else
            \def\pgfmathresult{nan}
        \fi
    },
    y filter/.code={
        \ifdim\thisrow{density} pt=0pt
            \def\pgfmathresult{nan}
        \fi
    },
] table[
    col sep=comma,
    x=bin_center,
    y=density
] {files/CSVs/SAI-S2.csv} \closedcycle;

\addplot[
    green!60!black,
    thick,
    fill=green!50,
    fill opacity=2.0,
    draw opacity=1,    
    pattern=grid,
    pattern color=green,
    area style,
    x filter/.code={
        \edef\tempa{\thisrow{class}}
        \def\tempb{bg}
        \ifx\tempa\tempb\else
            \def\pgfmathresult{nan}
        \fi
    },
    y filter/.code={
        \ifdim\thisrow{density} pt=0pt
            \def\pgfmathresult{nan}
        \fi
    },
] table[
    col sep=comma,
    x=bin_center,
    y=density
] {files/CSVs/SAI-S2.csv} \closedcycle;

\pgfmathsetmacro{\threshold}{0.548}
\pgfmathsetmacro{\Kappa}{11.5}
\pgfmathsetmacro{\scale}{0.1}

\addplot[
    black,
    thick,
] coordinates {(\threshold,0) (\threshold,\scale)};

\addplot[
    black!70,
    dotted,
    thick,
    domain=\threshold-1:\threshold+1,
    samples=200,
] {\scale * (1/(1 + exp(-\Kappa*(x - \threshold))))};

\node[
    draw,
    fill=white,
    rounded corners,
    align=left,
    font=\scriptsize,
    anchor=north west,
    inner sep=1.5pt,
] at (rel axis cs:0,1) {
$\Weights = 0.43$\\[-0.8pt]
$\theta = 0.548$\\[-0.8pt]
$\AdjustmentMaskSlope = 11.7$
};
\end{axis} 
\node[
    anchor=north,
    font=\scriptsize
] at (current bounding box.south) {\small \;\;\;\;\;\;{\SAI} (S2)};
\end{tikzpicture} \hspace{-14pt} 
\begin{tikzpicture} 

\begin{axis}[
    font=\tiny,
     width=4.1cm,
    height=4.5cm,
    xmin=-1, xmax=1,
    ymin=0, ymax=0.25,
    grid=both,
    grid style={gray!20},
    axis x line*=bottom,
    axis y line*=left,
    legend style={
        at={(1.05,1.18)},
        cells={anchor=west},
        draw=none,
        fill=none,
    },   
    legend columns=3,
    yticklabel style={
        /pgf/number format/fixed,
        /pgf/number format/precision=3
    },
    yticklabel={
        \ifdim\tick pt=0pt
        \else
            \pgfmathprintnumber{\tick}
        \fi
    },
    legend image code/.code={
        \draw[#1] (0cm,0cm) -- (0.3cm,0cm);
    }
]

\addplot[
    red,
    thick,
    smooth,
    fill=red!50,
    fill opacity=0.5,
    draw opacity=1,
    x filter/.code={
        \edef\tempa{\thisrow{class}}
        \def\tempb{fire}
        \ifx\tempa\tempb\else
            \def\pgfmathresult{nan}
        \fi
    },
    y filter/.code={
        \ifdim\thisrow{density} pt=0pt
            \def\pgfmathresult{nan}
        \fi
    },
] table[
    col sep=comma,
    x=bin_center,
    y=density
] {files/CSVs/STI-S2.csv} \closedcycle;

\addplot[
    green!60!black,
    thick,
    fill=green!50,
    fill opacity=2.0,
    draw opacity=1,    
    pattern=grid,
    pattern color=green,
    area style,
    x filter/.code={
        \edef\tempa{\thisrow{class}}
        \def\tempb{bg}
        \ifx\tempa\tempb\else
            \def\pgfmathresult{nan}
        \fi
    },
    y filter/.code={
        \ifdim\thisrow{density} pt=0pt
            \def\pgfmathresult{nan}
        \fi
    },
] table[
    col sep=comma,
    x=bin_center,
    y=density
] {files/CSVs/STI-S2.csv} \closedcycle;

\pgfmathsetmacro{\threshold}{0.471}
\pgfmathsetmacro{\Kappa}{11.5}
\pgfmathsetmacro{\scale}{0.25}

\addplot[
    black,
    thick,
] coordinates {(\threshold,0) (\threshold,\scale)};

\addplot[
    black!70,
    dotted,
    thick,
    domain=\threshold-1:\threshold+1,
    samples=200,
] {\scale * (1/(1 + exp(-\Kappa*(x - \threshold))))};

\node[
    draw,
    fill=white,
    rounded corners,
    align=left,
    font=\scriptsize,
    anchor=north west,
    inner sep=1.5pt,
] at (rel axis cs:0,1) {
$\Weights = 0.97$\\[-0.8pt]
$\theta = 0.471$\\[-0.8pt]
$\AdjustmentMaskSlope = 11.7$
};
\end{axis} 
\node[
    anchor=north,
    font=\scriptsize
] at (current bounding box.south) {\small \;\;\;\;\;\;{\SATI} (S2)};
\end{tikzpicture} \hspace{-14pt} 
\begin{tikzpicture} 

\begin{axis}[
    font=\tiny,
     width=4.1cm,
    height=4.5cm,
    xmin=-0.5, xmax=2.5,
    ymin=0,
    grid=both,
    grid style={gray!20},
    axis x line*=bottom,
    axis y line*=left,
    legend style={
        at={(1.05,1.18)},
        cells={anchor=west},
        draw=none,
        fill=none,
    },   
    legend columns=3,
    yticklabel style={
        /pgf/number format/fixed,
        /pgf/number format/precision=3
    },
    yticklabel={
        \ifdim\tick pt=0pt
        \else
            \pgfmathprintnumber{\tick}
        \fi
    },
    legend image code/.code={
        \draw[#1] (0cm,0cm) -- (0.3cm,0cm);
    }
]

\addplot[
    red,
    thick,
    smooth,
    fill=red!50,
    fill opacity=0.5,
    draw opacity=1,
    x filter/.code={
        \edef\tempa{\thisrow{class}}
        \def\tempb{fire}
        \ifx\tempa\tempb\else
            \def\pgfmathresult{nan}
        \fi
    },
    y filter/.code={
        \ifdim\thisrow{density} pt=0pt
            \def\pgfmathresult{nan}
        \fi
    },
] table[
    col sep=comma,
    x=bin_center,
    y=density
] {files/CSVs/consensus-S2.csv} \closedcycle;

\addplot[
    green!60!black,
    thick,
    fill=green!50,
    fill opacity=2.0,
    draw opacity=1,    
    pattern=grid,
    pattern color=green,
    area style,
    x filter/.code={
        \edef\tempa{\thisrow{class}}
        \def\tempb{bg}
        \ifx\tempa\tempb\else
            \def\pgfmathresult{nan}
        \fi
    },
    y filter/.code={
        \ifdim\thisrow{density} pt=0pt
            \def\pgfmathresult{nan}
        \fi
    },
] table[
    col sep=comma,
    x=bin_center,
    y=density
] {files/CSVs/consensus-S2.csv} \closedcycle;

\pgfmathsetmacro{\threshold}{1.6}
\pgfmathsetmacro{\Kappa}{11.5}
\pgfmathsetmacro{\scale}{0.3}

\addplot[
    black,
    thick,
] coordinates {(\threshold,0) (\threshold,\scale)};

\addplot[
    black!70,
    dotted,
    thick,
    domain=\threshold-1:\threshold+1,
    samples=200,
] {\scale * (1/(1 + exp(-\Kappa*(x - \threshold))))};

\node[
    draw,
    fill=white,
    rounded corners,
    align=left,
    font=\scriptsize,
    anchor=north west,
    inner sep=1.5pt,
] at (rel axis cs:0,1) {
$\delta = 1.96$\\[-0.8pt]
$\gamma = 8.949$
};
\end{axis} 
\node[
    anchor=north,
    font=\scriptsize
] at (current bounding box.south) {\small \;\;\;\;\;\;{ALL-Weighted} (S2)};
\end{tikzpicture}

\caption{Distribution of fire and background (non-fire) pixels for Landsat-8 (L8) and Sentinel-2 (S2) across the four (\STGI, \ACST, \SAI, and \SATI) considered spectral indices. Vertical lines indicate the decision thresholds learned from the training folds. The rightmost plots show the weighted combination of indices (\texttt{ALL-Weighted}), where individual responses are aggregated using the optimized weights ($\Weights$).}
  \label{fig:plots}
\end{figure*}

Fig.~\ref{fig:plots} illustrates the distribution of fire and background pixels for a representative test fold, together with the decision thresholds learned from the training folds. The observed separability patterns are consistent with the quantitative analysis reported in Table~\ref{tab:mean_params}, with indices with higher weights displaying better class separability. In particular, $\SATI$ and $\ACST$ exhibit the most pronounced class separation for both Landsat-8 and Sentinel-2, followed by $\STGI$, while $\SAI$ shows substantial overlap between classes, indicating weaker discriminative capability.

Importantly, despite the limited separability of certain individual indices (e.g., $\SAI$), the weighted combination of all indices—denoted as \texttt{ALL-Weighted}—yields the most effective class discrimination. This result highlights the role of the learned aggregation weights ($\Weights$), which modulate the contribution of each index according to its empirical relevance, thereby enhancing overall separability.
It is also worth noting that the optimal decision thresholds appear slightly shifted with respect to the empirical distributions shown in the figure. This behavior is expected, as the thresholds are estimated from disjoint training folds and then evaluated on unseen data. 

\begin{figure}[!htb]
\centering
\scriptsize 
\setlength{\tabcolsep}{1pt} 
\renewcommand{\arraystretch}{1.1} 
\hspace{-5pt}

\subfloat[]{
\begin{tabular}{c c c c c}
Input & {\STGI} & {\ACST} & {\SAI} & {\SATI}\\
\includegraphics[width=3.2cm,height=3.2cm]{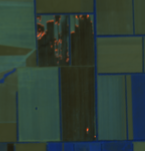} &
\includegraphics[width=3.2cm,height=3.2cm]{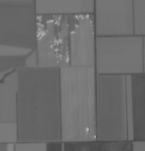} &
\includegraphics[width=3.2cm,height=3.2cm]{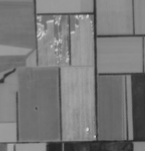} &
\includegraphics[width=3.2cm,height=3.2cm]{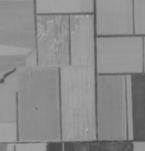} &
\includegraphics[width=3.2cm,height=3.2cm]{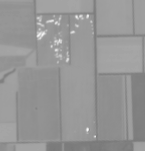}\\
\includegraphics[width=3.2cm,height=3.2cm]{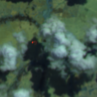} &
\includegraphics[width=3.2cm,height=3.2cm]{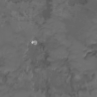} &
\includegraphics[width=3.2cm,height=3.2cm]{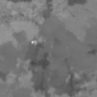} &
\includegraphics[width=3.2cm,height=3.2cm]{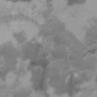} &
\includegraphics[width=3.2cm,height=3.2cm]{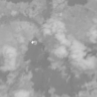}\\
\end{tabular}
\vspace{-6pt}
}  \vspace{5pt}

\hspace{-5pt}
\subfloat[]{
\begin{tabular}{c c c c c}
\includegraphics[width=3.2cm,height=3.2cm]{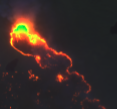} &
\includegraphics[width=3.2cm,height=3.2cm]{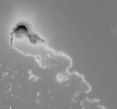} &
\includegraphics[width=3.2cm,height=3.2cm]{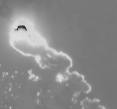} &
\includegraphics[width=3.2cm,height=3.2cm]{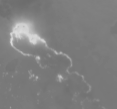} &
\includegraphics[width=3.2cm,height=3.2cm]{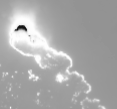}\\
\includegraphics[width=3.2cm,height=3.2cm]{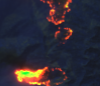} &
\includegraphics[width=3.2cm,height=3.2cm]{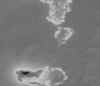} &
\includegraphics[width=3.2cm,height=3.2cm]{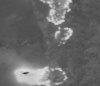} &
\includegraphics[width=3.2cm,height=3.2cm]{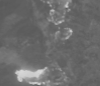} &
\includegraphics[width=3.2cm,height=3.2cm]{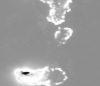}\\
\end{tabular}
\vspace{-6pt}
}  
\caption{Qualitative comparison of spectral index responses to active fire events. Columns represent the input imagery and corresponding index maps ({\STGI}, {\ACST}, {\SAI}, and {\SATI}): (a) samples with low-intensity or small-scale fire events; and (b) samples with high-intensity fires.}
\label{fig:index-samples}
\end{figure}

To better exemplify how each spectral index captures fire properties, Fig.~\ref{fig:index-samples} illustrates the response of each index to different active fire events. As observed in Fig.~\ref{fig:index-samples}(a), the {\SAI} index shows limited sensitivity to small or low-intensity fires when compared to the other indices, failing to clearly highlight these subtle events. In contrast, for high-intensity scenarios, Fig.~\ref{fig:index-samples}(b), {\SAI} shows a markedly stronger response, prominently highlighting the fire cores (as indicated by the green fire tones) and yielding a pronounced activation in the most intense regions, whereas the remaining indices display comparatively attenuated responses.

To further assess the contribution of each spectral index, Fig.~\ref{fig:indices_ablation} presents a quantitative analysis in which only the {\BranchB} branch of the proposed framework is trained and evaluated (I/I configuration), considering different combinations, including individual indices, pairwise combinations, three-index combinations, and the full set of indices.
The $F1$-scores in Fig.~\ref{fig:indices_ablation}(a) indicate that, among single-index configurations (first three rows), {\SATI} emerges as the most discriminative descriptor ($F1 = 80.6\%$), substantially outperforming {\STGI} ($65.7\%$) and {\ACST} ($55.9\%$).
On the other hand, the standalone {\SAI} index is omitted, as it does not provide sufficient discriminative power to separate fire from non-fire regions, resulting in unstable or suboptimal behavior. This limitation is consistent with the qualitative observations in Fig.~\ref{fig:index-samples}, where {\SAI} exhibits reduced sensitivity to small or low-intensity fire events. This limitation is consistent with the qualitative observations in Figs.~\ref{fig:index-samples} and \ref {fig:plots}, as well as Table~\ref {tab:mean_params}, where {\SAI} exhibits reduced sensitivity to small or low-intensity fire events, leading to an overlap between fire and non-fire properties, and ultimately, to a smaller weight when combining all the indices. Given that the majority of fire occurrences in the dataset correspond to small or spatially sparse events, the limited responsiveness of {\SAI} in such conditions compromises its effectiveness as an isolated feature.

The pairwise combinations of indices reveal consistent trends. The weakest configuration is {\ACST-\SAI} ($F1 = 62.0\%$), which is consistent with the limited performance of these indices when evaluated individually. In contrast, the {\ACST-\SATI} combination achieves the highest pairwise performance ($F1 = 85.3\%$), evidencing a relevant degree of feature complementarity. Furthermore, combinations involving {\SAI} systematically outperform their single-index counterparts, suggesting that, although {\SAI} exhibits poor individual performance, it captures auxiliary features that enhance the overall representation when combined with other indices.

For three-index combinations, the lowest performance is observed for {\STGI-\ACST-\SAI} ($F1 = 74.3\%$), comprising the individually weaker indices. In contrast, all combinations including {\SATI} achieve $F1$ scores above $80\%$, further highlighting its dominant contribution. Finally, the full combination of indices (\texttt{ALL}) yields the best overall performance ($F1 = 86.1\%$), confirming the benefit of integrating complementary spectral information.

To further assess the relative contribution of each index, we define the normalized weight for index $i$ as 
$(\Weights_i \big/ \left({\small \sum_j} \Weights_j\right)) \times 100$, for $\{i,j\} \in \{\STGI,\ACST,\SAI,\SATI\}$, as shown in Fig.~\ref{fig:indices_ablation}(b). This normalization induces a unit-sum constraint over the weight vector, thereby ensuring scale invariance and facilitating meaningful comparison across heterogeneous index combinations. Under this formulation, single-index cases trivially assign the entire contribution (100\%) to the corresponding index.
The learned weight distributions exhibit a consistent pattern across pairwise and higher-order index combinations. With the exception of a single configuration, {\SAI} systematically receives the lowest relative contribution to the final decision, suggesting a comparatively limited influence when integrated with other indices. Nevertheless, its weight remains strictly non-zero across all configurations, indicating that {\SAI} consistently provides complementary information that contributes to the overall decision process.

Furthermore, the learned weight distributions reveal a pronounced sensor-dependent behavior. For S2, the optimization procedure consistently assigns greater relative contribution to {\SATI} whenever it is included, indicating that this index encodes salient and complementary information that is preferentially exploited by the model. This effect is particularly evident in lower-order combinations, where {\SATI} often dominates the contribution among competing indices. In contrast, for L8, the contributions are more evenly distributed across indices --- albeit not uniformly --- with {\ACST} frequently attaining the highest relative contribution when present, suggesting a more balanced yet still preferential weighting scheme.

\begin{figure}[!htb]
\centering
\begin{tikzpicture}[scale=1.0]
\begin{axis}[
    height=5cm,
    width=15cm,
    ybar,
    bar width=15pt,
    ymin=40,
    ymax=100,
    enlarge x limits=0.03,
    ylabel={\large F1-score (\%)},
    xlabel={\large (a)},
    xtick=data,
    nodes near coords,
    nodes near coords style={
       font=\footnotesize,
       /pgf/number format/.cd,
       fixed,
       precision=1,
       /pgf/number format/fixed zerofill,       
    },
    xticklabels={
        \footnotesize \STGI,
        \footnotesize \ACST,
        \footnotesize \SATI,
        \footnotesize \STGI-\ACST,
        \footnotesize \STGI-\SAI,
        \footnotesize \STGI-\SATI,
        \footnotesize \ACST-\SAI,
        \footnotesize \ACST-\SATI,
        \footnotesize \SAI-\SATI,
        \footnotesize \STGI-\ACST-\SAI,
        \footnotesize \STGI-\ACST-\SATI,
        \footnotesize \STGI-\SAI-\SATI,
        \footnotesize \ACST-\SAI-\SATI,
        \footnotesize \STGI-\ACST-\SAI-\SATI\;(\texttt{ALL})
    },
    xticklabel style={rotate=30, anchor=east},
    legend image code/.code={
        \draw[#1, fill=#1] (0cm,-0.1cm) rectangle (0.3cm,0.2cm);
    },
]

\addplot+[
    fill=gray!60!black!50,
    draw=black
] plot [error bars/.cd, y dir=both, y explicit]
coordinates {
    (0,65.65) +- (0,0)
    (1,55.87) +- (0,0)
    (2,80.59) +- (0,0)
    (3,76.44) +- (0,0)
    (4,76.24) +- (0,0)
    (5,78.58) +- (0,0)
    (6,62.02) +- (0,0)
    (7,85.31) +- (0,0)
    (8,83.04) +- (0,0)
    (9,74.32) +- (0,0)
    (10,85.08) +- (0,0)
    (11,82.68) +- (0,0)
    (12,85.38) +- (0,0)
    (13,86.04) +- (0,0)
};

\end{axis}
\end{tikzpicture}

\begin{tikzpicture}[scale=1.5]

\foreach \row [count=\y] in {
    {100.0,0,0,0,   100.0,0,0,0},
    {0,100.0,0,0,   0,100.0,0,0},
    {0,0,100.0,0,   0,0,100.0,0},
    {0,0,0,100.0,   0,0,0,100.0},
    {45.2,54.8,0,0, 46.7,53.3,0,0},
    {59.8,0,40.2,0, 61.8,0,38.2,0},
    {45.6,0,0,54.4, 42.5,0,0,57.5},
    {0,83.0,17.0,0, 0,97.1,2.9,0},
    {0,53.1,0,46.9, 0,41.8,0,58.2},
    {0,0,37.7,62.3, 0,0,24.0,76.0},
    {44.4,41.4,14.2,0, 41.1,33.7,25.2,0},
    {29.2,41.8,0,29.1, 16.4,37.4,0,46.2},
    {33.9,0,35.7,30.4, 33.8,0,27.0,39.2},
    {0,46.3,9.0,44.7, 0,37.5,7.8,54.6},
    {28.2,29.8,17.6,24.4, 19.4,27.5,16.5,36.5},
} {
    \foreach \val [count=\x] in \row {
        \pgfmathsetmacro{\colorval}{\val}
        \pgfmathsetmacro{\colorval}{min(70,10 + (\val/60)*70)}
        
        \node[
    fill={\ifnum\x<5 purple!\colorval \else orange!\colorval \fi},
    minimum width=15mm,
    minimum height=6mm,
    inner sep=0pt,
    outer sep=0pt,
    text=black,
    font=\fontsize{8}{8}\selectfont
] at ({\x + (\x>4 ? 0.2 : 0)}, -\y*0.4)
{\pgfmathprintnumber[fixed,precision=2]{\val}};
    }
}

\node at (1,0.0) {\footnotesize $\Weights_{\STGI}$};
\node at (2,0.0) {\footnotesize $\Weights_{\ACST}$};
\node at (3,0.0) {\footnotesize $\Weights_{\SAI}$};
\node at (4,0.0) {\footnotesize $\Weights_{\SATI}$};

\node at (5.2,0.0) {\footnotesize $\Weights_{\STGI}$};
\node at (6.2,0.0) {\footnotesize $\Weights_{\ACST}$};
\node at (7.2,0.0) {\footnotesize $\Weights_{\SAI}$};
\node at (8.2,0.0) {\footnotesize $\Weights_{\SATI}$};

\node at (2.5,0.49) {\small \textbf{Landsat-8 (L8)}};
\node at (6.7,0.49) {\small \textbf{Sentinel-2 (S2)}};
\node at (3.5,-6.7) {\footnotesize (b)};

\foreach \label [count=\y] in {
    \STGI,
    \ACST,
    \SAI,
    \SATI,
    \STGI-\ACST,
    \STGI-\SAI,
    \STGI-\SATI,
    \ACST-\SAI,
    \ACST-\SATI,
    \SAI-\SATI,
    \STGI-\ACST-\SAI,
    \STGI-\ACST-\SATI,
    \STGI-\SAI-\SATI,
    \ACST-\SAI-\SATI,
    (\texttt{ALL})\;\STGI-\ACST-\SAI-\SATI
} {
    \node[anchor=east] at (0.5,-\y*0.4) {\footnotesize \label};
}
\end{tikzpicture}

\caption{Performance and contribution analysis of spectral index combinations: (a) F1-score (\%) for different index combinations evaluated on the combined Landsat-8 and Sentinel-2 test set under the (I/I) setting; and (b) the heatmap of normalized index contributions derived from the learned weights for each configuration.}
\label{fig:indices_ablation}
\end{figure}

\begin{figure}[!htb]
\centering
\includegraphics[scale=0.4]{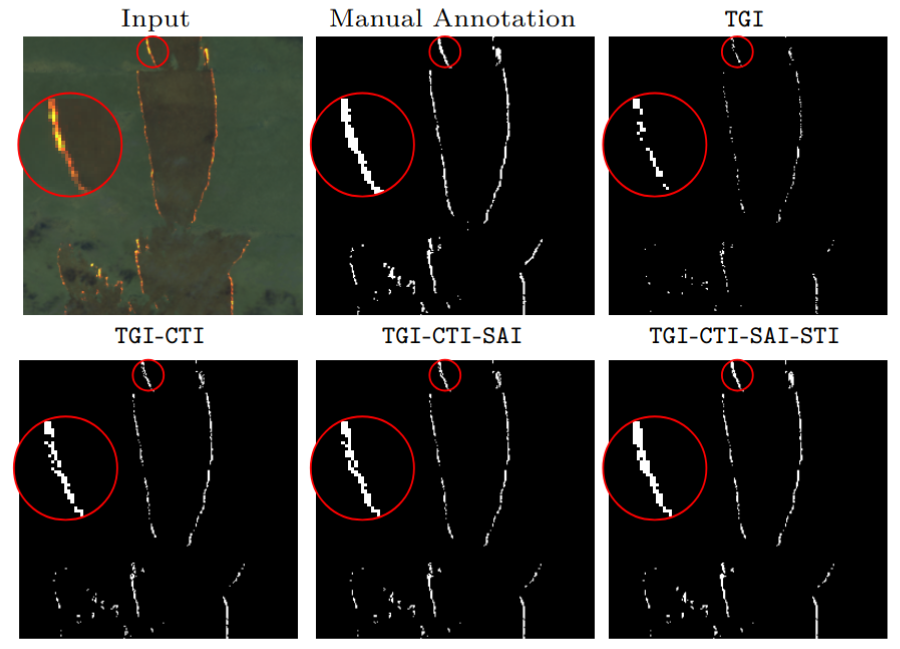}

\caption{\rev{Qualitative analysis of the incremental contribution of spectral indices for active fire segmentation. The first two columns show a Sentinel-2 input image patch and the respective manual annotation, while the remaining columns present fire predictions using increasing index combinations. The integration of complementary indices progressively improves the detection of fire regions. The red circles show magnified views of the same region.}}
\label{fig:spectral-quality}

\end{figure}

\rev{To complement the quantitative evaluation, Fig.~\ref{fig:spectral-quality} provides a qualitative analysis of the incremental contribution of spectral indices for an individual Sentinel-2 sample. Starting from the {\STGI} index alone and progressively incorporating additional indices, the figure illustrates how complementary spectral information improves the detection of active fire regions. While individual indices capture only a subset of the fire pixels, the integration of multiple indices progressively recovers additional fire areas, with the full combination of four indices producing a response closer to the manual annotation.}

Overall, these results indicate that the proposed parameterization exhibits a consistent and adaptive behavior across different sensors and training configurations. The learned parameters systematically adjust the decision boundaries to reflect sensor-specific characteristics, while the relative weighting of spectral indices aligns with their empirical discriminative capacity. This agreement between parameter optimization and observed performance suggests that the model captures meaningful patterns in the data rather than relying on fixed human thresholds.
Moreover, our analysis shows that the decisions produced by the proposed {\BranchB} branch can be interpreted in a more direct manner than usual deep learning models. 

\subsection{\revB{Cross-Region Generalization Analysis}}\label{sec:scene-cross}

\revB{To further assess the model's generalization across geographically distinct regions, we additionally performed experiments using a stricter scene-level partitioning protocol. To this end, the Sentinel-2 and Landsat-8 scene patches were 
assigned to five mutually exclusive geographic regions, whose distributions of fire-containing and total patches are summarized in Table~\ref{tab:regional_distribution}. The distribution varies substantially across regions: Eurasia accounts for the largest shares of both the total patches (43.7\%) and fire-containing patches (39.3\%), whereas Oceania contributes the smallest shares (7.7\% and 7.2\%, respectively). This geographic imbalance poses additional challenges for evaluating cross-region generalization.}

\begin{table}[!htb]
\centering
\caption{\revB{Distribution of fire-containing and total patches across the five geographic regions represented in the Landsat-8 (L8) and Sentinel-2 (S2) datasets used for scene-level evaluation.}}
\label{tab:regional_distribution}
\renewcommand{\arraystretch}{1.2}
\setlength{\tabcolsep}{8pt}
\revB{
\begin{tabular}{lrr}
\toprule
\textbf{Region} &
\textbf{Patches w/ fire} &
\textbf{Number of patches} \\
\midrule
Africa         & 131 & 3,402 \\
Eurasia        & 191 & 8,960 \\
North America  & 72  & 4,114 \\
Oceania        & 35  & 1,577 \\
South America  & 57  & 2,457 \\
\midrule
\textbf{Total} & \textbf{486} & \textbf{20,510} \\
\bottomrule
\end{tabular}}
\end{table}

\revB{Table~\ref{tab:cross_scene} reports the average performance across five rounds of cross-region, scene-level evaluation. In each round, one geographic region is held out exclusively for testing, while all scenes from the remaining four regions are split into training (80\%) and validation (20\%) sets. For example, when Oceania is held out, scenes from Africa, Eurasia, North America, and South America are used for training and validation, while the model is evaluated on previously unseen scenes from Oceania. This procedure is repeated until each of the five regions has served as the test region exactly once. For brevity, we report results using U-Net as the backbone, as it achieved the best overall performance among the evaluated deep architectures. The network configurations are described in Sec.~\ref{sec:settings}.}

\begin{table}[!htb]
\centering
\caption{\revB{Cross-region generalization performance. U-Net is evaluated as a standalone baseline and as the deep-learning backbone of DI/DI, while I/I relies exclusively on spectral indices. Metrics are reported as mean $\pm$ standard deviation across the five held-out regions.}}
\label{tab:cross_scene}
\revB{
\renewcommand{\arraystretch}{1.2}
\setlength{\tabcolsep}{6pt}
\begin{tabular}{
l
c
r@{$\pm$}>{\scriptsize}r
r@{$\pm$}>{\scriptsize}r
r@{$\pm$}>{\scriptsize}r
}
\toprule
\textbf{Model} &
\textbf{Parameters} &
\multicolumn{2}{c}{\textbf{$P$ (\%)}} &
\multicolumn{2}{c}{\textbf{$R$ (\%)}} &
\multicolumn{2}{c}{\textbf{$F1$ (\%)}} \\
\midrule
U-Net         & 31M      & 77.8 & 11 & 82.9 & 11 & 79.6 & 8 \\
Ours (I/I)    & 26       & 86.1 & 4  & 86.3 & 10 & 85.9 & 5 \\
Ours (DI/DI)  & 31M + 26 & 86.4 & 3  & 86.4 & 11 & 86.0 & 5 \\
\bottomrule
\end{tabular}
}
\end{table}

\revB{As reported in Table~\ref{tab:cross_scene}, the proposed DI/DI configuration yielded the highest mean precision, recall, and F1-score, closely followed by the I/I configuration. Both configurations outperformed the standalone U-Net in every geographical region. DI/DI outperformed I/I in Africa, North America, and Oceania, with differences of 0.34, 1.44, and 0.66 percentage points, respectively. Conversely, I/I outperformed DI/DI in Eurasia and South America by 0.94 and 1.00 percentage points, respectively. These results indicate that the two proposed configurations achieve similar mean performance overall, with modest regional variations.}

\revB{Notably, compared with the results in Table~\ref{tab:results_cross}, the cross-region experiments yield a mean F1-score of 86.0\% for DI/DI, only 0.8 percentage points below its reference value of 86.8\%, while I/I achieves 85.9\%, nearly matching its reference value of 86.0\%. These results indicate that both configurations maintain comparable overall performance under the stricter scene-level data separation protocol.}

\section{\revB{Limitations}}~\label{sec:limitations}

\revB{Although the datasets used in our experiments comprise 13 Landsat-8 and 26 Sentinel-2 source scenes, yielding 20,510 non-overlapping image patches distributed across five geographic regions worldwide, they do not fully represent the diversity of geographic, seasonal, atmospheric, and radiometric conditions encountered in satellite imagery. Accordingly, the reported results should be interpreted in the context of the evaluated protocols, scenes and sensors, rather than as evidence of generalization across all possible acquisition conditions. Further evaluation using a larger and more diverse collection of scenes, covering additional geographic regions, seasons, and acquisition conditions, would provide stronger evidence of the robustness and generalization capabilities of the proposed framework.}

\section{Conclusions and Future Directions}
\label{sec:conclusion}

In this study, we propose a dual-branch architecture that exploits spectral correspondences in the SWIR-2, SWIR-1, and NIR bands from Landsat-8 and Sentinel-2 for joint active fire segmentation across both sensors. The first branch, referred to as the {\BranchA} branch, uses deep feature extractors to model complex spatial and contextual patterns of wildfire activity --- U-Net, DAFDM, and \rev{SpectralGPT} were tested as backbones. The second branch, referred to as the {\BranchB} branch, introduces four spectral descriptors designed to encode complementary radiometric and thermal signatures of active fire. In contrast to traditional spectral index–based approaches relying on fixed thresholds, the proposed formulation expresses these descriptors through differentiable activation functions with learnable parameters, enabling adaptive decision boundaries while \revB{maintaining interpretability}.

Experimental results show that the joint optimization of the {\BranchA} and {\BranchB} branches yields the highest performance on the combined L8+S2 dataset, achieving an average F1-score of 86.8\% under five-fold cross-validation, with consistent gains observed across all folds relative to both traditional fixed-threshold methods and standalone deep models. This result indicates that the two branches capture complementary information, leading to a more robust decision. 
\rev{A central contribution of this work is the proposed {\BranchB} branch, which achieved an F1-score of 86.0\% when used independently despite being parameterized by only 13 learnable parameters per sensor. 
This shows that a compact and interpretable spectral decision module, formulated via differentiable thresholding, can achieve competitive performance even without deep feature extraction, while maintaining low computational cost --- with inference times below 2 ms per batch on GPU and 4 ms per batch on CPU.}

We also conduct a comprehensive ablation study of the {\BranchB} branch, examining the contribution of each spectral descriptor (TGI, CTI, SAI, and STI) through qualitative visualizations, quantitative assessment of their relative weights in the final decision, and an analysis of the induced decision boundaries through the distribution of fire and non-fire pixels in the test set. The results show that the proposed {\BranchB} branch consistently outperforms the fixed-threshold approach from~\citet{Murphy2016}, which is based on the same spectral bands but is more prone to false positives.

We further conduct cross-dataset experiments, showing that training on one satellite and testing on the other leads to a substantial performance degradation, primarily due to differences in spatial resolution and spectral characteristics. In contrast, when training jointly on both datasets (S2+L8), the model achieves comparable performance across individual sensors, with a maximum F1-score difference of only 0.9 percentage points when evaluated separately on L8 or S2. This result indicates that the proposed architecture does not bias the learning process toward a specific sensor, but instead learns representations that generalize consistently across both domains. Moreover, we adapt the foundation model \rev{SpectralGPT} to the active fire segmentation task, showing that it can be effectively specialized to this domain despite the absence of prior work in this direction. Nevertheless, its performance remains inferior to that of simpler models, such as U-Net, as well as DAFDM, which was specifically designed for fire detection. A notable finding is that, within the considered experimental setting, the increased complexity of \rev{SpectralGPT} did not translate into superior performance. This behavior is likely associated with the limited amount of task-specific data available for fine-tuning, consistent with recent studies indicating that highly parameterized models may struggle to generalize in settings with scarce annotations or when the target class occupies a small fraction of the image~\cite{Fusioka2024b,Tran2025}. However, when combined with the {\BranchB} branch, the performance gap relative to other models is reduced, indicating that the proposed spectral component provides complementary information that enhances the effectiveness of large pre-trained models.

Future research directions may include the design of additional spectral descriptors and additional studies of the framework’s transferability to other multispectral sensors with compatible SWIR bands. \rev{Another promising direction is the development of adaptive calibration strategies for conventional spectral-index approaches based on fixed thresholds, as it may enhance the flexibility of rule-based methods while preserving their interpretability. Exploring specialized loss functions and sampling strategies to better address the severe class imbalance inherent to wildfire detection also constitutes a promising direction.} Furthermore, the integration of the {\BranchB} Branch into deep architectures --- e.g., as a latent attention mechanism or an internal module --- remains an open direction.


\bibliographystyle{IEEEtranN}

{ 
  \footnotesize
  \bibliography{bibliography}

@ARTICLE{10916803,
  author={Lu, Siqi and Guo, Junlin and Zimmer-Dauphinee, James R. and Nieusma, Jordan M. and Wang, Xiao and VanValkenburgh, Parker and Wernke, Steven A. and Huo, Yuankai},
  journal={IEEE Geoscience and Remote Sensing Magazine}, 
  title={Vision Foundation Models in Remote Sensing: A survey}, 
  year={2025},
  volume={13},
  number={3},
  pages={190-215},
  doi={10.1109/MGRS.2025.3541952}}

@article{Schroeder2014,
    title = "The New {VIIRS} 375m active fire detection data product: Algorithm description and initial assessment",
    journal = "Remote Sensing of Environment",  
    volume = "143",
    year = "2014",
    issn = "0034-4257",
    author = "Wilfrid Schroeder and Patricia Oliva and Louis Giglio and Ivan A. Csiszar",
}

@article{Murphy2016,
    author = {Murphy, Sam W. and {de Souza Filho}, Carlos Roberto and Wright, Rob and Sabatino, Giovanni and {Correa Pabon}, Rosa},
    issn = {00344257},
    journal = {Remote Sensing of Environment, Elsevier},
    pages = {78--88},
    publisher = {Elsevier},
    title = {{HOTMAP: Global hot target detection at moderate spatial resolution}},
    volume = {177},
    year = {2016}
}

@article{Schroeder2016,
    author = {Schroeder, Wilfrid and Oliva, Patricia and Giglio, Louis and Quayle, Brad and Lorenz, Eckehard and Morelli, Fabiano},
    issn = {0034-4257},
    journal = {Remote Sensing of Environment, Elsevier},
    month = {nov},
    pages = {210--220},
    publisher = {Elsevier},
    title = {{Active fire detection using Landsat-8/OLI data}},
    volume = {185},
    year = {2016}
}

@article{Kumar2018,
    author = {Kumar, S. S. and Roy, D. P.},
    issn = {17538955},
    journal = {International Journal of Digital Earth},
    number = {2},
    pages = {154--178},
    publisher = {Taylor & Francis},
    title = {{Global operational land imager Landsat-8 reflectance-based active fire detection algorithm}},
    volume = {11},
    year = {2018}
}

@inproceedings{KatoNakamura2017,
   author = {Soushi Kato and Ryosuke Nakamura},
   booktitle={IEEE International Geoscience and Remote Sensing Symposium}, 
   isbn = {978-1-5090-4951-6},
   issue = {1},
   month = {7},
   pages = {831-833},
   title = {Detection of thermal anomaly using {S}entinel-2{A} data},
   year = {2017},
}

@article{Liu2021,
   author = {Yongxue Liu and Weifeng Zhi and Bihua Xu and Wenxuan Xu and Wei Wu},   
   issn = {0924-2716},
   issue = {November 2020},
   journal = {{ISPRS} Journal of Photogrammetry and Remote Sensing, Elsevier},
   pages = {174-193},
   publisher = {Elsevier},
   title = {High-temperature anomalies from {S}entinel-2 {MSI} images},
   volume = {177},
   year = {2021},
}

@article{Hu2021,
    title = {Sentinel-2 {MSI} data for active fire detection in major fire-prone biomes: A multi-criteria approach},
    journal = {International Journal of Applied Earth Observation and Geoinformation},
    volume = {101},
    year = {2021},
    issn = {1569-8432},
    author = {Xikun Hu and Yifang Ban and Andrea Nascetti}
}

@article{Pereira2021,
    title = {Active fire detection in {L}andsat-8 imagery: A large-scale dataset and a deep-learning study},
    journal = {ISPRS Journal of Photogrammetry and Remote Sensing, Elsevier},
    volume = {178},
    pages = {171-186},
    year = {2021},
    issn = {0924-2716},
    publisher = {Elsevier},
    author = {Gabriel H.A. {Pereira} and Andre Minoro {Fusioka} and Bogdan Tomoyuki {Nassu} and Rodrigo {Minetto}}
}

@article{Rostami2022,
    AUTHOR = {Rostami, Amirhossein and Shah-Hosseini, Reza and Asgari, Shabnam and Zarei, Arastou and Aghdami-Nia, Mohammad and Homayouni, Saeid},
    TITLE = {Active Fire Detection from {L}andsat-8 Imagery Using Deep Multiple Kernel Learning},
    JOURNAL = {Remote Sensing},
    publisher = {MDPI},
    VOLUME = {14},
    YEAR = {2022},
    NUMBER = {4},
    ARTICLE-NUMBER = {992},
    ISSN = {2072-4292},
}

@article{Fusioka2024a,
  author={Fusioka, André Minoro and Pereira, Gabriel Henrique de Almeida and Nassu, Bogdan Tomoyuki and Minetto, Rodrigo},
  journal={IEEE Journal of Selected Topics in Applied Earth Observations and Remote Sensing}, 
  title={Active Fire Segmentation: A Transfer Learning Study From {L}andsat-8 to {S}entinel-2}, 
  year={2024},
  volume={17},
  number={},
}

@article{Fusioka2024b,
  author={Fusioka, Andre M. and Pereira, Gabriel H. de A. and Nassu, Bogdan T. and Minetto, Rodrigo},
  journal={IEEE Geoscience and Remote Sensing Letters}, 
  title={Sentinel-2 Active Fire Segmentation: Analyzing Convolutional and Transformer Architectures, Knowledge Transfer, Fine-Tuning, and Seam Lines}, 
  year={2024},
  volume={21},
  number={},
}

@article{Gao2025,
   author = {Xu Gao and Wenzhong Shi and Min Zhang and Lukang Wang},
   issn = {21511535},
   journal = {IEEE Journal of Selected Topics in Applied Earth Observations and Remote Sensing},
   publisher = {Institute of Electrical and Electronics Engineers Inc.},
   title = {{DAFDM}: A Discerning Deep Learning Model for Active Fire Detection Based on {L}andsat-8 Imagery},
   year = {2025},
}

@INPROCEEDINGS{8517622,
  author={Vermote, E. and Roger, J.C. and Franch, B. and Skakun, Sergii},
  booktitle={IEEE International Geoscience and Remote Sensing Symposium (IGARSS)}, 
  title={LaSRC (Land Surface Reflectance Code): Overview, application and validation using MODIS, VIIRS, LANDSAT and Sentinel 2 data's}, 
  year={2018},
  volume={},
  number={},
  pages={8173-8176},
  doi={10.1109/IGARSS.2018.8517622}
}

@inproceedings{Sen2Cor,
  title     = {Sentinel-2 Sen2Cor: L2A processor for users},
  author    = {Louis, Jerome and Debaecker, Vincent and Pflug, Bringfried and Main-Korn, Magdalena and Bieniarz, Jakub and Mueller-Wilm, Uwe and Cadau, Enrico and Gascon, Ferran},
  booktitle = {Living Planet Symposium},
  year      = {2016},
  volume    = {740},
  pages     = {1-8},
  series    = {ESA Special Publication}
}

@inproceedings{
    satmae2022,
    title={Sat{MAE}: Pre-training Transformers for Temporal and Multi-Spectral Satellite Imagery},
    author={Yezhen Cong and Samar Khanna and Chenlin Meng and Patrick Liu and Erik Rozi and Yutong He and Marshall Burke and David B. Lobell and Stefano Ermon},
    booktitle={Neural Information Processing Systems (NIPS)},
    editor={Alice H. Oh and Alekh Agarwal and Danielle Belgrave and Kyunghyun Cho},
    year={2022},
}

@InProceedings{Ronneberger2015,
    author="Ronneberger, Olaf
    and Fischer, Philipp
    and Brox, Thomas",
    title="{U-Net}: Convolutional Networks for Biomedical Image Segmentation",
    booktitle="Medical Image Computing and Computer-Assisted Intervention (MICCAI)",
    year="2015",
    publisher="Springer International Publishing",
    pages="234--241",
    isbn="978-3-319-24574-4"
}

@article{Chen2017,
  author       = {Liang{-}Chieh Chen and
                  George Papandreou and
                  Florian Schroff and
                  Hartwig Adam},
  title        = {Rethinking Atrous Convolution for Semantic Image Segmentation},
  journal      = {CoRR},
  volume       = {abs/1706.05587},
  year         = {2017},
  url          = {http://arxiv.org/abs/1706.05587},
  eprinttype   = {arXiv},
  eprint       = {1706.05587},
  bibsource    = {dblp computer science bibliography, https://dblp.org}
}

@inproceedings{Xie2021,
 author = {Xie, Enze and Wang, Wenhai and Yu, Zhiding and Anandkumar, Anima and Alvarez, Jose M. and Luo, Ping},
 booktitle = {Neural Information Processing Systems (NIPS)},
 editor = {M. Ranzato and A. Beygelzimer and Y. Dauphin and P.S. Liang and J. Wortman Vaughan},
 pages = {12077--12090},
 publisher = {Curran Associates, Inc.},
 title = {SegFormer: Simple and Efficient Design for Semantic Segmentation with Transformers},
 volume = {34},
 year = {2021}
}

@article{Hong2024,
   author = {Danfeng Hong and Bing Zhang and Xuyang Li and Yuxuan Li and Chenyu Li and Jing Yao and Naoto Yokoya and Hao Li and Pedram Ghamisi and Xiuping Jia and Antonio Plaza and Paolo Gamba and Jon Atli Benediktsson and Jocelyn Chanussot},
   doi = {10.1109/TPAMI.2024.3362475},
   issn = {19393539},
   issue = {8},
   journal = {IEEE Transactions on Pattern Analysis and Machine Intelligence (TPAMI)},
   pages = {5227-5244},
   pmid = {38568772},
   publisher = {IEEE Computer Society},
   title = {{SpectralGPT}: Spectral Remote Sensing Foundation Model},
   volume = {46},
   year = {2024},
}

@ARTICLE{Sun2023,
  author={Sun, Xian and Wang, Peijin and Lu, Wanxuan and Zhu, Zicong and Lu, Xiaonan and He, Qibin and Li, Junxi and Rong, Xuee and Yang, Zhujun and Chang, Hao and He, Qinglin and Yang, Guang and Wang, Ruiping and Lu, Jiwen and Fu, Kun},
  journal={IEEE Transactions on Geoscience and Remote Sensing (TGRS)}, 
  title={{RingMo}: A Remote Sensing Foundation Model With Masked Image Modeling}, 
  year={2023},
  volume={61},
  number={},
  pages={1-22},
}

@article{Tran2025,
   author = {Anh Tran and Minh Tran and Esteban Marti and Jackson Cothren and Chase Rainwater and Sandra Eksioglu and Ngan Le},
   issn = {20724292},
   issue = {16},
   journal = {Remote Sensing},
   month = {8},
   publisher = {Multidisciplinary Digital Publishing Institute (MDPI)},
   title = {{Land8Fire}: A Complete Study on Wildfire Segmentation Through Comprehensive Review, Human-Annotated Multispectral Dataset, and Extensive Benchmarking},
   volume = {17},
   year = {2025},
}

@INPROCEEDINGS{Wang2020,
  author={Wang, Qilong and Wu, Banggu and Zhu, Pengfei and Li, Peihua and Zuo, Wangmeng and Hu, Qinghua},
  booktitle={IEEE/CVF Conference on Computer Vision and Pattern Recognition (CVPR)}, 
  title={{ECA-Net}: Efficient Channel Attention for Deep Convolutional Neural Networks}, 
  year={2020},
  volume={},
  number={},
  pages={11531-11539},
}

@misc{Fmow2022,
      title={Functional Map of the World --- {S}entinel-2 corresponding images}, 
      author={Yezhen Cong and Samar Khanna and Chenlin Meng and Patrick Liu and Erik Rozi and Yutong He and Marshall Burke and David B. Lobell and Stefano Ermon},
      year={2022},
      url={https://purl.stanford.edu/vg497cb6002}, 
}

@INPROCEEDINGS{Bigearthnet2019,
  author={Sumbul, Gencer and Charfuelan, Marcela and Demir, Begüm and Markl, Volker},
  booktitle={IEEE International Geoscience and Remote Sensing Symposium (IGARSS)}, 
  title={Bigearthnet: A Large-Scale Benchmark Archive for Remote Sensing Image Understanding}, 
  year={2019},
  volume={},
  number={},
  pages={5901-5904},
}

@article{Giglio1999,
    author = { L.   Giglio  and  J. D.   Kendall  and  C. O.   Justice },
    title = {Evaluation of global fire detection algorithms using simulated {AVHRR} infrared data},
    journal = {International Journal of Remote Sensing},
    volume = {20},
    number = {10},
    year  = {1999},
    publisher = {Taylor & Francis},
}

@article{Giglio2000,
    author = {L. Giglio  and  J. D.   Kendall  and  C. J.   Tucker },
    title = {Remote sensing of fires with the {TRMM VIRS}},
    journal = {International Journal of Remote Sensing},
    volume = {21},
    number = {1},
    year  = {2000},
    publisher = {Taylor & Francis},
}

@article{Maier2013,
    title = "Sensitivity of the {MODIS} fire detection algorithm ({MOD}14) in the savanna region of the Northern Territory, {A}ustralia",
    journal = "ISPRS Journal of Photogrammetry and Remote Sensing",
    volume = "76",
    year = "2013",
    issn = "0924-2716",
    author = "Stefan W. Maier and Jeremy Russell-Smith and Andrew C. Edwards and Cameron Yates",
}

@INPROCEEDINGS{Cicala2018,
    author={Cicala, L. and Angelino, C. V. and Fiscante, N. and Ullo, S. L.},
    booktitle={IEEE International Conference on Environmental Engineering}, 
    title={{L}andsat-8 and {S}entinel-2 for fire monitoring at a local scale: A case study on {V}esuvius}, 
    year={2018},
    volume={},
    number={},
}

@article{Liangrocapart2020,
   author = {Sompong Liangrocapart and Suphongsa Khetkeeree and Bannakorn Petchthaweetham},
   isbn = {9781728164861},
   journal = {International Conference on Electrical Engineering, Electronics, Computer, Telecommunications and Information Technology},
   title = {Thermal Anomaly Level Algorithm for Active Fire Mapping by Means of {S}entinel-2 Data},
   year = {2020},
}

@inproceedings{YahuiLiu2021,
 author = {Liu, Yahui and Sangineto, Enver and Bi, Wei and Sebe, Nicu and Lepri, Bruno and Nadai, Marco},
 booktitle = {Neural Information Processing Systems (NIPS)},
 editor = {M. Ranzato and A. Beygelzimer and Y. Dauphin and P.S. Liang and J. Wortman Vaughan},
 pages = {23818--23830},
 publisher = {Curran Associates, Inc.},
 title = {Efficient Training of Visual Transformers with Small Datasets},
 volume = {34},
 year = {2021}
}

@article{Li2026,
title = {SeaMo: A season-aware multimodal foundation model for remote sensing},
journal = {Information Fusion, Elsevier},
volume = {125},
pages = {103334},
year = {2026},
issn = {1566-2535},
author = {Xuyang Li and Chenyu Li and Gemine Vivone and Danfeng Hong}
}

@ARTICLE{XuyangLi2026,
  author={Li, Xuyang and Li, Chenyu and Ghamisi, Pedram and Hong, Danfeng and Benediktsson, Jón Atli and Chanussot, Jocelyn},
  journal={IEEE Transactions on Geoscience and Remote Sensing (TGRS)}, 
  title={FlexiMo: A Flexible Remote Sensing Foundation Model}, 
  year={2026},
  volume={64},
  number={},
  pages={1-16}
}

@ARTICLE{JiayuanLi2026,
  author={Li, Jiayuan and Wang, Zhen and Sun, Xiao and Xu, Nan and You, Zhuhong and Huang, Deshuang},
  journal={IEEE Transactions on Geoscience and Remote Sensing (TGRS)}, 
  title={AutoSAM: Auto-Prompting Mamba-Based Vision Foundation Model for Multimodal Remote Sensing Semantic Segmentation}, 
  year={2026},
  volume={64},
  number={},
  pages={1-21}
}

@InProceedings{Kirillov2023,
    author    = {Kirillov, Alexander and Mintun, Eric and Ravi, Nikhila and Mao, Hanzi and Rolland, Chloe and Gustafson, Laura and Xiao, Tete and Whitehead, Spencer and Berg, Alexander C. and Lo, Wan-Yen and Dollar, Piotr and Girshick, Ross},
    title     = {Segment Anything},
    booktitle = {IEEE/CVF International Conference on Computer Vision (ICCV)},
    year      = {2023},
    pages     = {4015-4026}
}
}

\end{document}